# Machine learning applications in breast cancer prediction using mammography

Harshvardhan GM[a,b], Kei Mori[b], Sarika Verma[b] and Lambros Athanasiou[b*]

[a]*Graduate School of Arts and Sciences, Boston University, Boston, MA 02215 USA*
[b]*Canon Medical Research USA, Inc., Cambridge, MA 02139 USA*
**corresponding author: lmathanas@gmail.com*

***Abstract*—Breast cancer is the second leading cause of cancer-related deaths among women. Early detection of lumps and subsequent risk assessment significantly improves prognosis. In screening mammography, radiologist interpretation of mammograms is prone to high error rates and requires extensive manual effort. To this end, several computer-aided diagnosis methods using machine learning have been proposed for automatic detection of breast cancer in mammography. In this paper, we provide a comprehensive review and analysis of these methods and discuss practical issues associated with their reproducibility. We aim to aid the readers in choosing the appropriate method to implement and we guide them towards this purpose. Moreover, an effort is made to re-implement a sample of the presented methods in order to highlight the importance of providing technical details associated with those methods. Advancing the domain of breast cancer pathology classification using machine learning involves the availability of public databases and development of innovative methods. Although there is significant progress in both areas, more transparency in the latter would boost the domain progress.**

***Index Terms*— convolutional neural networks (CNN), breast cancer, CBIS-DDSM, machine learning, deep learning.**

## I. INTRODUCTION

BREAST cancer (BCa) is the second leading cause of death due to cancer in women. In the United States alone, there is a 1 in 8 chance that a woman develops BCa in her lifetime, with a 0.5% increase in incidence rates per year [1]. Most abnormal breast lumps are benign and do not grow outside the breast, thus are not life-threatening. BCa is a metastatic cancer that can spread to surrounding organs with an increased risk of fatality. Such lumps that tend to spread are termed malignant, thus making distinguishing a suspicious growth in the breast tissue between malignant and benign very important. Early detection can significantly increase the chances of survival and drastically improve prognosis [2]. Due to the timely categorization of an abnormal breast lump, the five-year relative survival rate of breast cancer patients in North America was over 80% [1].

Breast screening for abnormality categorization can be performed through various modalities: mammography (MG) [3], ultrasound (US) [4], magnetic resonance imaging (MRI) [5], and histopathology (HP) [6]. MG is the most commonly utilized modality for screening BCa patients owing to the ease with which an abnormal region can be detected due to higher intensities depicting an abnormality in the MG, and is often regarded as the gold standard for the purpose [7].

US is used as an alternative form of screening. Apart from 2D grayscale images, US imaging can be combined as color US images with Shear Wave Elastography (SWE) features, and Nagakami distribution color images [8]. Other popular forms of US imaging techniques are power Doppler, color Doppler, and 3D [9]. However, US imaging can be particularly problematic when screening asymptomatic women due to a high frequency of false positives and false negatives. Its complex structure and presence of speckle noise require highly skilled radiologists with specialized experience in BCa screening [10]. The third modality, MRI, is a highly sensitive screening method that combines various views with radio waves and magnetic fields to provide detailed scans of a patient’s breast. MRI is an expensive mode of screening and can miss cancerous regions [11]. Once a suspicious lesion is identified through any of the three imaging modalities described above, HP evaluation is performed next. HP, also referred to as “biopsy”, involves the surgical extraction of a whole tissue from the suspected breast mass which is prepared by staining the thinly sectioned tissue sample with a dye such as Haemotoxylin and Eosin (H&E) or via Immunohistochemistry (IHC) staining [12].

Artificial Intelligence (AI) computer aided diagnosis (CAD) methods have been developed for medical imaging for a multitude of ailments that surpass human-level performance [13,14]. Several AI methods have been developed for BCa screening, specific to each modality: MG [15], US [16], MRI [17], and HP [18]. For MG, these CAD methods have been shown to considerably reduce radiologist workloads by 60-70% [19,20]. This, coupled with a worldwide shortage of radiologists [21], makes the case for integrating AI methods into current BCa screening procedures stronger. Several companies including Canon Medical Systems USA [22], General Electric [23], and Google Health [24] are investing in AI-assisted CAD tools for BCa screening, which further strengthens the market footprint for AI in MG.

Research on advancing CAD methods for BCa screening prompted the development and release of several open-access mammography datasets (some for non-commercial use only), such as; Digital Database for Screening Mammography (DDSM) [25], Curated Breast Imaging Subset of Digital Database for Screening Mammography (CBIS-DDSM) [26], Mammographic Image Analysis Society (MIAS) [27], INbreast [28], and Emory Breast Imaging Dataset (EMBED) [29]. With the help of publicly available MG screening studies, several CAD tools have been approved for clinical use [30]. More recently, with the advent of Machine Learning (ML) in cancer radiology and pathology [31], researchers worldwide have employed methods, such as Convolutional Neural Networks (CNN), for automated abnormality detection in MG [32,33]. Several traditional ML methods and neural networks have been used for BCa diagnosis using datasets apart from CBIS-DDSM; DDSM [34], MIAS [35,36], BreakHis [37], and custom datasets [38,39].

Several surveys, too, in the literature have reviewed previous works in the field of ML for BCa detection [32,33,40,41]. However, to the best of our knowledge, most do not review the feasibility of reimplementing the proposed methods as there is seldom any comment on the degree of reproducibility. In general, reproducibility of a proposed approach is negatively impacted by several missing technical details and lack of associated code (e.g., a GitHub repository). TABLE I demonstrates this issue in the current state of surveys in the field. Implementing the surveyed methods becomes tedious due to the multitude of published items. A comprehensive survey that compares previous work based on their methodologies, and further attempts to implement them, would allow for valuable insights on reproducibility of published methods. We believe, this work would enable a transparent research environment, where implementation details would promote time efficient future advancements.

CBIS-DDSM is the database that has a significant amount of data (>1.5 k) that can be used to train a CNN algorithm. It can be used for both commercial and non-commercial applications and has high-quality region-of-interest (ROI) masks. Therefore, we focus our comprehensive and systematic survey on the CBIS-DDSM database, by first comparing previously published methodologies, and then implementing a sample of to share valuable insights on reproducibility of each method. Our contributions can be summarized in three points below:

(i) We examined the CBIS-DDSM dataset, and discuss its metadata and various descriptors, average image dimensions, and average size of the annotated region-of-interests (ROIs) in the context of breast MG datasets.

(ii) We reviewed CNN-based methods, specifically for the CBIS-DDSM dataset, providing an overview and comparing each approach.

(iii) Selected approaches from the reviewed methods were re-implemented, with presentation and discussion on problems encountered during their implementation.

## II. THE CBIS-DDSM DATASET

CBIS-DDSM [26] is a standardized and curated subset of the DDSM database [25] that includes 753 calcification and 891 mass studies with segmented ROI region(s) for each study. The subset curation was performed by trained radiologists, who also removed questionable cases with ROIs that did not contain any suspicious lesions. The dataset is provided in train and test splits that are stratified by the Breast Imaging Reporting and Data System (BI-RADS) [42] assessment of the pathologies. Higher BI-RADS scores, assigned by the radiologists, implicate higher associated risk. The data for each ROI is listed in comma-separated values (CSV) files, and each entry in the CSV has an associated full mammogram, ROI mask, and a cropped patch of the size of the ROI bounding box. Since there can be multiple ROIs in a single breast, there are a total of 3568 ROIs (1696 mass ROIs and 1872 calcification ROIs). TABLE II includes the descriptions of each ROI study in the CSV.

Further, we present a ROI size analysis for the CBIS-DDSM dataset which helps determine features in the dataset that may be correlated to the pathology. The average height and width of all the mammograms in the CBIS-DDSM dataset are $3138 \pm 555$ px., and $5220 \pm 671$ px., respectively. Due to the extensive mammogram sizes, it is generally practical for CAD tools to work with only the ROIs which contain suspicious lesions. Fig. 1 presents information about the ROI size distribution across categories. Malignant ROIs have a 40% higher average height and width than benign and benign without callback pathologies, indicating that bigger ROIs are more likely to be malignant. We can also see that the benign without callback cases for mass in Fig. 1 (a) are much closer in average size to the benign cases, and are very few (141 ROIs), as compared to the calcification cases in Fig. 1 (b) which shows benign without callback cases to be generally smaller than benign cases, and also much higher in number (541 ROIs) than the mass pathology. The average values of ROI sizes for calcification cases are significantly higher due to several large ROIs that contain calcifications spread across major parts of the breast. A positive correlation between breast density level and the size of the ROI for mass cases can be established in Fig. 1 (c), while the same is not true for calcifications (d). One of the strongest known risk factors for BCa is mammographic density, and the risk is higher for women with higher breast densities [82]. This observation is corroborated by Fig. 1 (c), however, the same may not be true for Fig. 1 (d) due to the aforementioned presence of very large calcification ROIs.

Fig. 1 (e) depicts that ROI sizes vary linearly with calcification types lucent center, punctate, pleomorphic, fine linear branching, amorphous, and vascular (only types with more than 50 ROIs are displayed). Fig. 1 (f) shows the average ROI sizes by calcification distribution. The mean height and width axes have a large range (300 px. – 900 px.), and a visible gap between segmental and regional, and other distribution types can be seen (only distributions with more than 30 ROIs are displayed). Segmental and regional distributions generally have larger ROIs because the calcifications are present in entire “segments” or “regions” of the breast. Calcification types vascular and amorphous, along with segmental and regional distributions may be the reason for higher overall calcification ROI sizes as compared to mass. A similar analysis was performed for other features in the dataset; however, significantly meaningful results were not observed. Although the size of cropped patches-ROIs are correlated to BCa in the CBIS-DDSM [26] dataset, this cannot be taken into account when developing an ML method.

**TABLE I:** OVERVIEW OF RECENT SURVEYS ON ML/DL FOR BCA CAD METHODS. THE “#M” FIELD INDICATES THE NUMBER OF METHODS THE SURVEY REFERS TO. THE “RI” INDICATES WHETHER ANY METHODS WERE RE-IMPLEMENTED. “RR” INDICATES WHETHER A REPRODUCIBILITY REVIEW WAS PROVIDED FOR ANY METHOD. THE “ST” FIELD INDICATES WHETHER THE SURVEY PROVIDES A TUTORIAL OR ANY RECOMMENDATIONS.

| Ref | Description | #M | RI | RR | ST |
|---|---|---|---|---|---|
| [40] | Compares and reiterates findings of state-of-the-art CNN methods for BCa classification, detection, and segmentation. | 67 | ✗ | ✗ | ✗ |
| [43] | Studies DL methods, datasets, evaluation metrics, and research questions and gaps for BCa diagnosis. | 46 | ✗ | ✗ | ✗ |
| [44] | Studies DL methods for histopathological BCa using the Scopus and Web of Science indexes. | 30 | ✗ | ✗ | ✗ |
| [45] | Reviews ML/DL approaches for BCa w.r.t. datasets, preprocessing, feature engineering, and extraction techniques, and transfer learning using DL. | 162 | ✗ | ✗ | ✗ |
| [46] | Analyzes different imaging modalities used in BCa and state-of-the-art ML methods for its detection. | 26 | ✗ | ✗ | ✗ |
| [47] | Reviews previous work in BCa detection and treatment using genetic sequencing or histopathological imaging using ML/DL approaches. | 73 | ✗ | ✗ | ✗ |
| [33] | Discusses recent breakthroughs, achievements, and advances in CAD for BCa, DL toolkits, and limitations of CNNs for BCa detection. | 28 | ✗ | ✗ | ✗ |
| [32] | Compares different paradigm approaches to BCa detection using ML/DL and discusses literature work based on different mammography tasks. | 41 | ✗ | ✗ | ✗ |
| [48] | Reviews CAD systems using ML/DL techniques for breast carcinoma diagnosis and discusses open issues, research gaps, and future directions. | 81 | ✗ | ✗ | ✗ |
| [49] | Compares different ML/DL methods for BCa classification. | 12 | ✗ | ✗ | ✗ |
| [50] | Studies preparation of histopathology whole slide images for BCa, and associated ML/DL methods for detection/segmentation. | 26 | ✗ | ✗ | ✗ |
| [51] | Reviews classification approaches using ML and CNN for BCa. | 15 | ✗ | ✗ | ✗ |
| [52] | Discusses DL/CNN methods in breast thermography and associated datasets, characteristics of normal and abnormal thermographs, and provides general recommendations for future work in thermography using ML/DL methods. | 17 | ✗ | ✗ | ✓ |
| [53] | Reviews DL applications for BCa diagnosis in ultrasound and mammography modalities and recent CAD systems leveraging DL. | 59 | ✗ | ✗ | ✗ |
| [54] | Reviews common BCa image modalities, databases, and DL application types. | 67 | ✗ | ✗ | ✗ |
| [55] | Provides an overview of DL-based CAD applications and discusses challenges and practical issues w.r.t clinical integration. | 61 | ✗ | ✗ | ✗ |
| [56] | Summarizes (ML and non-ML) CAD systems for histopathological BCa diagnosis. | 21 | ✗ | ✗ | ✗ |
| [57] | Discusses CNN-based models for mammographic BCa diagnosis and provides a pros/cons analysis for each method. | 18 | ✗ | ✗ | ✗ |
| [41] | Reviews CNN and ML-based approaches to BCa image classification. | 84 | ✗ | ✗ | ✗ |
| [58] | Conducts a review of ML-based approaches to BCa in compliance with the PRISMA recommendations [59] | 32 | ✗ | ✗ | ✓ |
| [60] | Discusses imaging and non-imaging features used for BCa risk prediction and DL modeling studies in compliance with PRISMA recommendations[59]. | 20 | ✗ | ✗ | ✗ |
| [61] | Provides a review of DL-based models for BCa diagnosis through MG including pros and cons of methods. | 35 | ✗ | ✗ | ✗ |
| Our study | Reviews ML/DL CAD methods that classify or detect-segment BCa images via MGs and provides re-implementation descriptions, reproducibility reviews, and discusses practical issues in the literature work. | 23 | ✓ | ✓ | ✓ |

The main reason is that each radiologist will provide a different ROI in size and shape. These observations describe general discrepancies and challenges encountered in publicly available datasets, and with that, we hope to provide an understanding of limitations involved in such initiatives.

## III. LITERATURE REVIEW

CBIS-DDSM is a relatively large (>1.5 k images) and accessible MG database, with verified sample labels and ROI segmentations. This, coupled with the commercial-friendly license, made it one of the most popularly used MG databases for ML based CAD methods [62,63]. Therefore, in this section, we review twenty-four (24) literature methods that use CBIS-DDSM dataset. These methods are categorized into (a) classification methods, and (b) detection/segmentation methods, and the majority of them are published in high quality journals. Classification methods set the mammogram’s pathology (benign or malignant) as the target variable to predict, while detection/segmentation methods try to detect (bounding-box) or segment the shape of a suspicious lesion ROI given a mammogram. The CBIS-DDSM reviewed methods are summarized in TABLE III. These methods were found from searches in the indices of IEEE Xplore, PubMed, Web of Science, Springer Link, and Science Direct (Elsevier) during July 2023. The major keywords used were: CBIS-DDSM, breast cancer, machine learning, CNN, and deep learning.

### *A. Classification methods*

CNNs are the most popularly used classification algorithms in the realm of CBIS-DDSM image classification. Pre-trained CNNs are often used under the name of “transfer learning”, as these models are initially trained on a larger source dataset, commonly the ImageNet [64], and then applied to specific problems such as BCa pathology classification. Transfer learning helps in the following ways: (a) it kickstarts training on a new domain, referred to as “finetuning”, by re-using low-level feature weights extracted from the source domain, as low-level features do not vary from domain to domain [65], and (b) by keeping certain parameters unlearnable (“weight freezing”), it allows for the use of CNNs with a high number of parameters at considerably lower computational budgets. Further, we categorize proposed classification related work into four sections: (a) pre-trained CNNs, (b) modified final classifiers, (c) full mammograms, and (d) ensemble methods.

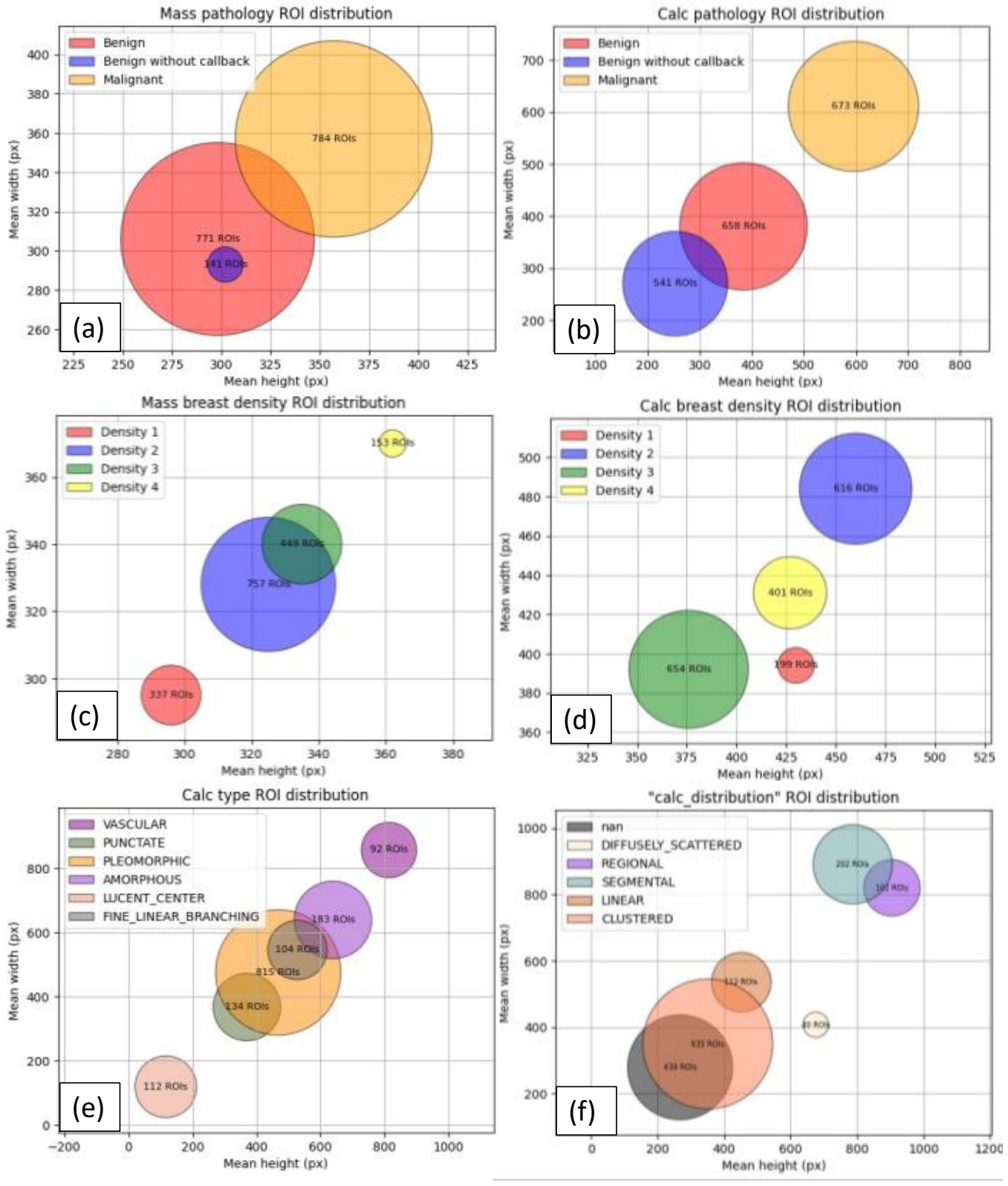

Fig. 1: Analysis of CBIS-DDSM ROI sizes across categories. Radii of circles are proportional to the number of samples, plotted on axes mean width (px) vs. mean height (px). (a)-(b): mass and calc pathology ROI size distribution, (c)-(d): mass and calc breast density ROI size distribution, (e): calc type ROI size distribution, and (f): “calc distribution” ROI size distribution.

**TABLE II:** DESCRIPTION OF CSV FILE COLUMNS IN THE CBIS-DDSM DATASET. ADDITIONAL COLUMNS COMPRISE FILE PATHS.

| Name | Description |
| --- | --- |
| patient_id | ID assigned to the mammogram study. This is not a unique patient identifier. |
| breast_densisty | Breast density as determined by the mammogram. Higher densities have higher intensity values. |
| left_or_right_breast | Indicative of breast side: left or right. |
| image_view | View of the mammogram: craniocaudal (CC) or mediolateral oblique (MLO). |
| abnormality | ID of the abnormality for the mammogram. |
| abnormality_type | Abnormality type: ‘mass’ or ‘calc’. |
| mass_shape | Shape of the mass, e.g., lobulated, oval, irregular, etc. (mass cases only) |
| mass_margins | Margins of the mass, e.g., spiculated, ill-defined, circumscribed, etc. (mass cases only) |
| calc_type | Type of calcification, e.g., amorphous, pleomorphic, punctate, etc. (calc cases only) |
| calc_distribution | Type of distribution of the calcifications, e.g., clustered, linear, regional, etc. |
| assessment | BI-RADS assessment: 0 to 5. |
| pathology | Pathology of the abnormality: malignant, benign without callback, or benign. Without callback refers to not requiring the patient return for subsequent diagnostic investigation. |
| subtlety | Subtlety of the abnormality (difficulty of viewing the abnormality in image): 1 to 5. |

***Pre-trained CNNs***. Alkhaleefah *et al.* (2020) [66] finetuned a pre-trained Visual Geometry Group – 19 (VGG) model with ImageNet weights on the CBIS-DDSM images and compared the finetuned model performance before and after data augmentation with an off-the-shelf VGG-16 and a ResNet50 [67]. With the reported test accuracy of 90%, they observed an increase of 5% and 10% after augmentation test performance for the finetuned VGG-19 over the non-finetuned VGG-19 and ResNet50, respectively. As one of the methods re-implemented in Section IV, we provide an extensive reproducibility review for their work. Khan *et al.* [68] proposed a Multi-View Feature Fusion (MVFF) CNN which combined CC and MLO views from the right and left sides for obtaining predictions. Their implementation consists of three stages: classification of mammogram as normal/abnormal, classification of abnormality as mass/calcification, and classification of pathology. With data augmentation, the third stage achieves a test accuracy of 77.6%. An individual CNN network is trained for each view, and they are used as feature extractors for ROI patches. The authors mention that early fusion [69] is applied during the training phase, wherein the feature vectors from each view are merged before prediction. We encountered several problems during our re-implementation of their work, which we shall discuss in Section IV.

Gonzalez-Fraga *et al.* (2022) [70] used Contrast Limited Adaptive Histogram Equalization (CLAHE) [71] for preprocessing mammograms, which is commonly used for MG feature engineering. They finetuned a pre-trained VGG-16 in two stages: first, the layers of the pre-trained VGG-16 were kept frozen while a newly added classifier at the end was trained with a high learning rate. Second, all the layers of the model were unfrozen, and a low learning rate was used for fine adjustment. To prevent the model from memorizing features, dropout [72], and L2 regularization [73] were used. Their method achieved 80% test accuracy in the 2-class classification problem of mass vs. benign.

***Modified final classifiers***. Generally, fully-connected linear layers are added to the end of CNN layers to map features to the number of classes for prediction. However, this choice is flexible, and a different classifier can be chosen to classify the CNN-extracted features. To this end, Ragab *et al.* (2019) [74] used a pre-trained AlexNet [75] and replaced the final classification head with a Support Vector Machine (SVM) [76] with a “medium Gaussian” kernel which attained a test accuracy of 87.2% - an increase of 14% when compared with the fully-connected layer. Similar to [70], they used CLAHE preprocessing and data augmentation to the data. Sajid *et al.* [77] (2023) used CNN features boosted with two handcrafted features; Histogram of Gradients (HOG) and Local Binary Pattern (LBP). Then, a “compact” version of the VGG-19 architecture with only eight layers was used. We provide an in-depth analysis of both previous methods in our re-implementation in Section IV. Hassan *et al.* (2020) [78], too, used a pre-trained AlexNet for CBIS-DDSM patch pathology classification, however, they reported 100% test accuracy. In general, getting a 100% test accuracy usually means that the classifier has seen the features in the test samples during training. Zahoor et al. (2022) [79] combined features from two pretrained CNNs finetuned on CBIS-DDSM – MobileNetV2 [96], and NASNetMobile [97], and these deep features are selected using a proposed Modified Entropy Whale Optimization Algorithm (ME-WOA), based on traditional WOA [125]. The selected features are then used for supervised learning using different classifiers such as SVMs with different kernels, Gaussian Naïve Bayes [98], and K-nearest neighbors [99]. They found that the fusion features with SVM using the ‘cubic’ kernel as the classifier achieved the highest test accuracy of 94%, even better than using ME-WOA on the fusion features with the SVM using the cubic kernel. Since they modified the traditional WOA implementation, providing code would have aided reproducibility. Nazir *et al.* (2022) [82] combined a vanilla CNN trained from scratch with InceptionV4 [100] CNN. The authors did not mention if the InceptionV4 made use of ImageNet weights. Features from InceptionV4 were fed to the vanilla CNN before prediction, and the hybrid model achieved 99% test accuracy. In the paper, there was no mention of the rationale behind why a hybrid model such as theirs improved test accuracy by 10% over using the individual models that formed the hybrid. Moreover, the removal of pectoral muscles, white labels, and borders from the mammograms was performed, however, details of this preprocessing were not provided. Their method takes the full mammogram as the input, thus not utilizing the ROIs provided in the dataset. Full mammogram images are very large, and we shall show in Section 0 that using them over ROI patches can lead to a loss of information about the ROI center, resulting in a degradation of model performance. Moreover, the paper’s contributions mentioned that augmentation was performed, however, it was not shown in the subsequent sections.

**TABLE III**: CAD METHODS USING THE CBIS-DDSM DATABASE. “TASK” INDICATES THE PURPOSE OF THE METHOD: CLASSIFY (CL), DETECT (DET) OR SEGMENT (SEG). “M/ C” INDICATES WHICH ABNORMALITY (MASS/CALC) TYPES WERE USED. “ROI” INDICATES WHETHER THE METHOD TOOK INTO CONSIDERATION THE ROI CONTEXT SIZE. “TEST RATIO” AND “VAL. RATIO” REFER TO THE TESTING SET RATIO, AND VALIDATION SET RATIO, RESPECTIVELY (E.G., 0.1 MEANS 10% OF ALL DATA). “METRICS” ARE THE REPORTED PERFORMANCE METRICS ON TEST SETS “NA” REFERS TO THE NON-AVAILABILITY OF DATA, AND “-” REFERS TO THE NON-APPLICABILITY OF THE FIELD. AUC: area under curve, acc: accuracy, and IoU: intersection over the union

| Ref | Method | Task | Remarks | Code | M/C | ROI | Full / patch | Test ratio | Val. ratio | Metrics |
|---|---|---|---|---|---|---|---|---|---|---|
| [62] | NASNet, MobileNet, VGG, ResNet, Xception, Inception, Inception ResNet | Cl | Adequate description of method. | ✗ | M | ✗ | Patch | 0.1 | 0.1 | 81% acc., 84% AUC |
| [80] | VGG19, ResNet50, MobileNet, Inception, Xception, Inception ResNetV2 | Cl | Inadequate preprocessing details. | ✗ | M, C | ✗ | Full | NA | - | 89% acc. |
| [81] | BreastNet18 (VGG16) | Cl | Adequate description of method. | ✗ | M | ✗ | Full | 0.2 | 0.1 | 98% acc. |
| [66] | VGG19 | Cl | Moderate description of method (Section IV). | ✗ | N/A | ✗ | Patch | 0.2 | NA | 90% acc., 96% AUC |
| [68] | 4-views, VGG-like network | Cl | Inadequate description of method (Section IV). | ✗ | M, C | ✗ | Patch | 0.1 | 0.2 | 77% acc., 76% AUC |
| [70] | VGG16 | Cl | Adequate description of method. | ✗ | M | ✗ | Patch | 0.2 | 0.2 | 80% acc. |
| [74] | AlexNet-SVM | Cl | Moderate description of method (Section IV). | ✗ | M | ✗ | Patch | 0.3 | - | 87% acc. |
| [78] | AlexNet | Cl | Missing code for MSER algorithm. | ✗ | M | ✗ | Patch | 0.16 | 0.08 | 100% acc. |
| [79] | SVM, MEWOA with MobileNet-V2, NASNet-Mobile | Cl | Missing code for MEWOA algorithm. | ✗ | M | ✗ | Full | NA | NA | 94% acc. |
| [82] | CNN-InceptionV4 | Cl | Missing code for hybrid model. | ✗ | M | ✗ | Full | 0.15 | - | 99.2% acc. |
| [83] | RGP-CNN, GGP-CNN | Cl | Adequate description of method. Code would aid reproduction. | ✗ | M, C | ✗ | Full | 0.2 | - | 76% acc. |
| [84] | Patch to whole image CNN | Cl | Complete description of method with code. | ✓ | M, C | ✗ | Full | 0.15 | 0.08 | 91% AUC |
| [85] | DE-Ada* | Cl | Various steps required in method, difficult to reproduce without code. | ✗ | M | ✗ | Full | 0.3 | - | 90% acc., 98% AUC |
| [86] | CoroNet (Xception) | Cl | Inadequate description of method. | ✗ | M, C | ✗ | Full | 0.1 | - | 94% acc. |
| [87] | Ensemble: AlexNet, VGG16, GoogLeNet, ResNet18, Inception-ResNet | Cl | Sufficient description of method. | ✗ | M, C | ✗ | Patch | 0.1 | 0.1 | 88% acc., 88% AUC |
| [88] | YOLO, ResUNet, Stacked ResNet ensemble | Det, seg, cl | Data preparation code was missing. | ✓ | M, C | ✗ | Patch | 0.1 | 0.1 | 95% acc. |
| [89] | Deep Cooperation CNN | Cl | Adequate description of method. | ✗ | M, C | ✓ | Patch | 0.1 | - | 91% acc., 98% AUC |
| [90] | Otsu thresholding, ensemble: AlexNet, ResNet, DenseNet | Seg, cl | Adequate description of method is provided, the method is complex. | ✗ | M, C | ✗ | Patch | 0.3 | - | 94% acc. |
| [91] | Modified U-Net, Inception, DenseNet, ResNet50, VGG16, MobileNet | Seg, cl | No description of modified U-Net and lack of code. | ✗ | N/A | ✗ | Patch | 1.0 | - | 98% acc. |
| [92] | U-Net | Seg | Adequate description of method. | ✗ | M | - | Full | 0.2 | - | 81% seg. acc., 65% IoU |
| [93] | Fusion YOLO | Det | Moderate description of method. Lack of code makes reproduction difficult. | ✗ | M, C | - | Full | 0.2 | 0.1 | 95% mass acc., 74% calc acc. |
| [94] | HRAK, SVM | Seg, cl | Method comprises of multiple steps: reproduce without code. | ✗ | M | ✗ | Full | 0.4 | - | 90% acc. |
| [95] | Connected U-Nets | Det, seg | Method has an associated GitHub repository | ✓ | M | - | Full mammogram | 0.2 | 0.1 | 80% IoU, 89% Dice score |
| [77] | cVGG+HOG+LBP | Cl | Moderate description of method (Section IV) | ✗ | M, C | ✗ | Full | 0.2 | - | 91% acc. |

***Full mammograms***. Recognizing the problem with full MG classification, Shu *et al.* (2020) [83] proposed a CNN with region-based pooling that handled the problem of classifying full mammograms without requiring detection annotations. Two pooling structures – region and global, were proposed. The region-based group-max pooling (RGP) divided the full mammogram into K sub-parts and selected only the features from the most suspicious foci. The global group-max pooling (GGP) structure, on the other hand, used all the channels from the last feature map of the CNN and selects the top K values from each channel. These top values were merged into a single vector for classification. It was shown that both RGP and GGP structures achieved 76% test accuracy on the CBIS-DDSM dataset for pathology classification. The method used to describe both pooling structures is technically sound and highly reproducible.

Shen *et al.* (2019) [84] converted a pretrained CNN patch classifier from recognizing regions to whole images by sliding the network over a full mammogram with some stride and then using the CNN’s probabilistic output heatmap as input to another convolutional layer for subsequent feature extraction from regions in the mammogram, to perform a classification task of discriminating between malignant and benign mammograms. Their end-to-end trainable method achieved 91% Area Under Receiver-Operating Characteristics Curve (AUC) on an independent CBIS-DDSM test set. The description of the conversion of the patch classifier to a whole image classifier was adequate, and the inclusion of open-access code makes their method reproducible. Also utilizing full mammograms, Zhang *et al.* (2020) [85] proposed “DE-Ada*” that integrated features extracted by different methods: scale-invariant feature transform (SIFT) [101], Gist [102], histogram of oriented gradients (HOG) [103], local binary patterns (LBP) [104], ResNet features [67], DenseNet features [105], and VGG16 features [106]. From these features, cross-modal semantics were computed using Discriminant Correlation Analysis (DCA) [107] which were combined with the original features. These cross-modal semantics were also used to calculate prior probabilities using the AdaBoost algorithm. Dynamic weights were assigned to each feature group using a modified Effective Range-based Gene Selection (ERGS) algorithm [87], and late-fusion ensemble voting was performed for predictions. While their method achieved 90% test accuracy on the CBIS-DDSM dataset, implementing the aforementioned steps for early-fusion, mid-level fusion, and late-fusion without a shared code repository makes their implementation very tedious to reproduce. Moreover, no data augmentation was performed.

Mobark *et al.* (2022) [86] introduced “CoroNet”, which was based on a pre-trained Xception CNN [108], to perform finetuning on full mammograms from CBIS-DDSM and achieved 94% accuracy in the four-class problem, where classes are mass malignant, mass benign, calc malignant, and calc benign. Data augmentation was performed; however, the kinds of augmentations and their parameters were not specified. Moreover, no feature engineering step (e.g., CLAHE) was mentioned.

***Ensemble methods***. Several ensemble methods have also been employed [87–89,109]. Arora et al. (2020) [87] used an ensemble CNN comprising various pretrained networks: AlexNet, VGG16, GoogLeNet [110], ResNet18, and Inception ResNet [100]. They concatenated the features extracted from these networks into a single vector for final classification. Operating on ROI patches preprocessed using histogram equalization and guided filtering for edge preservation [111], their ensemble model achieved 88% test accuracy on CBIS-DDSM. Notably, no data augmentation was performed. Baccouche *et al.* (2022) [88] used a stacked pretrained ResNet ensemble, comprising ResNet50V2, ResNet101V2, and ResNet152V2, and similar to [87], merged their features and fed them to a fully-connected meta-classifier. The difference in their method was that they extracted the ROIs using a You Only Look Once (YOLO) model [112], then segmented the detected bounding box to obtain a precise lesion segmentation using a ResUNet [113]. Although CBIS-DDSM data already provides annotated ROIs, their approach was end-to-end, covering detection, segmentation, and classification. Using mass segmentation, their method achieved 95% test accuracy.

Tang *et al.* (2019) [89] proposed a “Deep Cooperation CNN” that composed features from two CNNs fed to a fully-connected classifier for prediction. The ROI patches were taken from both DDSM and CBIS-DDSM by extracting the ROI patches with padding for providing context. Each ROI was randomly cropped thrice, and the training set was augmented using random flips and rotations. Their method, with a reported test accuracy of 91%, was unique due to random ROI cropping and also providing context through padding. Hekal *et al.* (2022) [109] used only the ROI pixels extracted using a binary mask generated from an automated Otsu thresholding [114]. Without data augmentation, these ROI segments were passed to an ensemble CNN comprising three networks: ResNet50, ResNet101, and DenseNet201. Similar to [87], the features were merged into a single vector and classified using an SVM. In the four-class pathology classification, their method achieved 94% test accuracy.

### *B. Detection and segmentation methods*

In this sub-section, we will review previous work in detecting or segmenting ROIs from mammograms, where detection refers to finding the center of the ROI and generating a rectangular bounding box around it, and segmentation refers to extracting the exact shape of the lesion, which is generally a more difficult task. The CBIS-DDSM dataset comes pre-segmented due to the availability of annotated ROI binary masks associated with each full mammogram, however, approaches exist that learn the segmentation and classification separately. When the system is composed of first detecting or segmenting ROIs and then classifying the pathology, the performance of the system is often limited by the accuracy of the detection/segmentation model. Salama & Aly (2021) [91] used a “modified” U-Net [115] to segment ROI patches from mammograms and tested several classification models (InceptionV3, DenseNet121, ResNet50, VGG16, and MobileNetV2) on the predicted ROI segmentation outputs, achieving over 90% accuracy using the U-Net with InceptionV3. However, there were several issues with their approach. From their results, it could be seen that the classification model performance increased when segmenting CBIS-DDSM ROIs from the mammograms as compared to using the ground truth ROI masks. Implicitly, the U-Net provided more accurate shapes of the lesion than the radiologist, which is hard to accept since the model itself was trained on the annotations provided by radiologists. Moreover, the authors did not discuss how they modified the U-Net, and why the CBIS-DDSM samples were only used for testing. These problems, with a lack of an associated code repository, make this method very difficult to reproduce.

Baccouche *et al.* (2022) [88], as discussed before, used YOLO [112] for ROI bounding box generation and a ResUNet [113] for segmenting the shape of the lesion from the bounding box, achieving 95% test accuracy on the CBIS-DDSM database. They made the modeling code open access which significantly increased the degree of reproducibility, however, the exact processing required to convert the CBIS-DDSM Digital Imaging and Communications in Medicine (DICOM) files to Portable Network Graphics (PNG) files was not provided in their GitHub repository. Ruchay *et al.* (2022) [92] used a vanilla U-Net to segment breast masses in CBIS-DDSM preprocessed with CLAHE. They noticed that the model performed poorly on small ROIs with an intersection over union (IoU) of $65 \pm 22\%$. On smaller ROIs, the model often output erroneous masks more in number than the ground truth masks.

Baccouche *et al.* (2021) [93] proposed a fusion YOLO model that combines lesions of mass and calc types and comprised three models – M1, M2, and M3 for mass only, mass + calc, and calc only respectively. The mass predictions from M1 and M2, and the calc predictions from M2 and M3 were fused at the final step. Their method achieved 95% detection accuracy rate, however, given the complexity of the fusion model, it makes their method very difficult to reproduce without code. Lbachir et al. (2020) [94] proposed Histogram Region Analysis K-Means (HRAK) for coarse segmentation of potential ROI regions from a whole mammogram after a fine segmentation step using Otsu’s method [114].

To deal with the false positive ROIs, they utilized several shape and texture features such as entropy, cluster prominence, cluster shade, convex area, etc., and fed these features to an SVM classifier to classify the segmented ROIs into normal and abnormal classes. The same features were then used to classify the pathology of the abnormal ROIs using SVM, which yielded 90% test accuracy on CBIS-DDSM. Their method is highly reproducible due to the abundance of details in each step; however, no reproducible code was provided. In another work, Baccouche *et al.* (2021) [95] proposed Connected-UNets for breast mass segmentation that connected the end of the decoder of one U-Net to the start of the encoder of a second U-Net. As a first step, they used YOLO to localize the ROIs. In the Connected U-Net model, the decoder blocks of the first U-Net were skip-connected to the encoder blocks of the second U-Net, thus allowing for a better flow of gradients between the two networks. Using Atrous Spatial Pyramid Pooling (ASPP) [116] as the transition between the two sub-networks, and acquiring synthetic data using Cycle Generative Adversarial Networks (CycleGAN) [117], they achieved an IoU of 80% on a CBIS-DDSM test set for mass segmentation. No classification of the detected ROIs was performed. Their implementation is reproducible due to the availability of an associated code repository on GitHub.

## IV. Re-Implementations

In this section, we report our experience of implementing four previously proposed BCa pathology classification methods. We provide a detailed overview of the approach before enlisting the problems that we faced (e.g., missing details, conceptual issues, etc.), and we report the assumptions that we had to make due to these problems. The four classification methods that we cover in this section are from Alkhaleefah *et al.* (2020) [66], Khan *et al.* (2019) [68], Ragab *et al.* (2019) [74] and Sajid *et. al.*[77]

These four methods were chosen since a) they provide a certain level of detail that allowed for comparative reproducibility testing, b) they presented novel approaches to the BCa pathology classification, and c) none of the chosen methods have any associated code. Originally, we also planned to implement Hassan *et al.* (2020) [78], Mobark *et al.* (2022) [86], and Gonzalez-Fraga *et al.* (2022) [70] however, missing details made it quite challenging to implement their approaches.

## A. *Alkhaleefah et al. (2020)* [66]

Alkhaleefah *et al.* finetuned a pretrained VGG-19 with ImageNet weights [66].

***Preprocessing***. There was no preprocessing applied to the patches.

***Data augmentation***. Five types of augmentations were applied to the patches – rotation in the range of 45° to 360°, flipping (horizontal and vertical), zooming (1.2x zoom in and 0.9x zoom out), contrast adjustment with intensity values in the range of 0.3 and 0.9, and brightness shifts with intensity values of ±25, ±50, and ±50. The total number of augmented samples was 104795, out of which 57726 were benign and 47070 malignant.

***Method***. Their method was straightforward in that they used pretrained models which are readily available in popular Python deep learning frameworks like TensorFlow [118] and PyTorch [119]. We used the TensorFlow library for our re-implementation.

***Reported*** result comparison. We compare the results obtained by us in the re-implementation and those reported in the paper. TABLE IV shows the performance metrics used for evaluation in the paper. Fig. 2 shows the reported Receiver-Operating Characteristics (ROC) curve juxtaposed with ours. We find there to be a large discrepancy between the reported and the attained metrics, and this can be attributed to the list of issues with the implementation that we discuss next.

***Issues***. There were several problems that we encountered during our re-implementation attempt. These are enlisted in TABLE V, which also has the assumptions we made for any missing details. These issues largely explain the discrepancy between the attained results and the reported results.

**TABLE IV:** PERFORMANCE METRICS FOR THE FINE-TUNED VGG-19 AFTER AUGMENTATION (ALKHALEEFAH ET AL. [66]).

| | Sensitivity | Specificity | AUC | Accuracy |
|---|---|---|---|---|
| Paper [66] | 92.7% | 85.9% | 95.9% | 90.38% |
| Our | 53.7% | 76.0% | 40.8% | 66.9% |

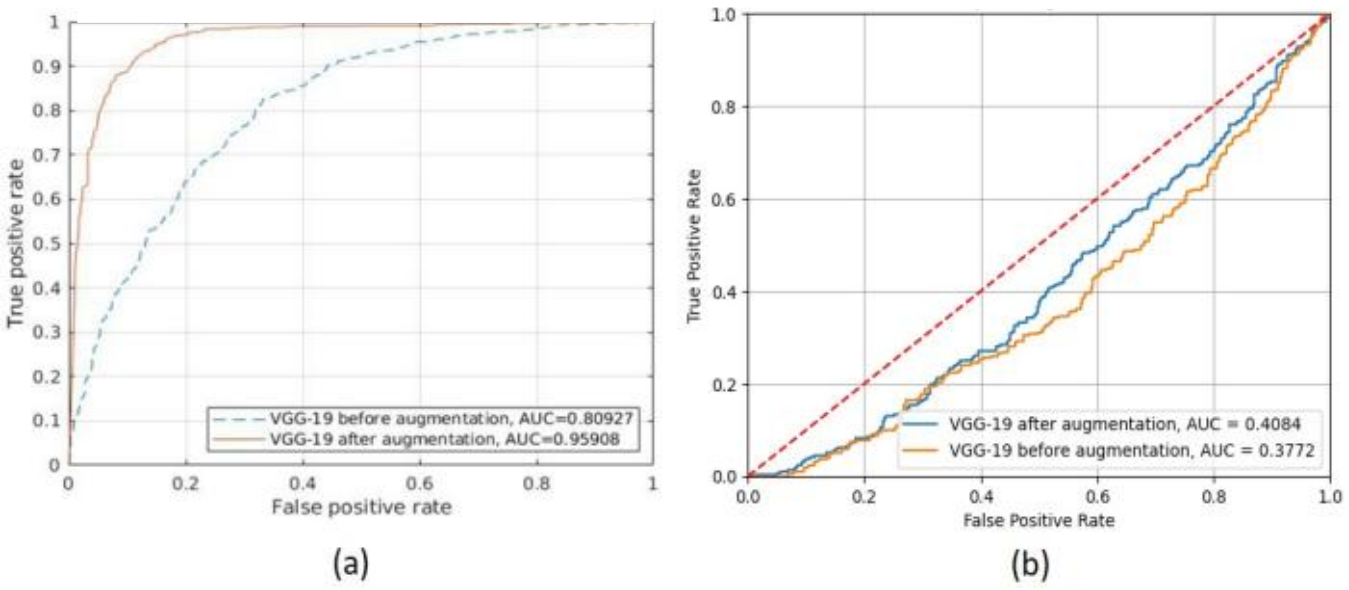

Fig. 2 ROC curves from (a) the paper [66], and (b) our re-implementation.

## B. *Khan et al. (2019)* [68]

Khan et al. proposed a Multi-View Feature Fusion (MVFF) based CNN model for mammogram pathology classification [68]. They combine features from all four views of the mammograms (L-CC, L-MLO, R-CC, and R-MLO) through early fusion to obtain a prediction. The overview of their approach is shown in Fig. 3. Their implementation consists of three stages, starting from classification into normal or abnormal mammogram, then into mass or calcification, and then into malignant or benign. For our purposes, we only implemented the third stage.

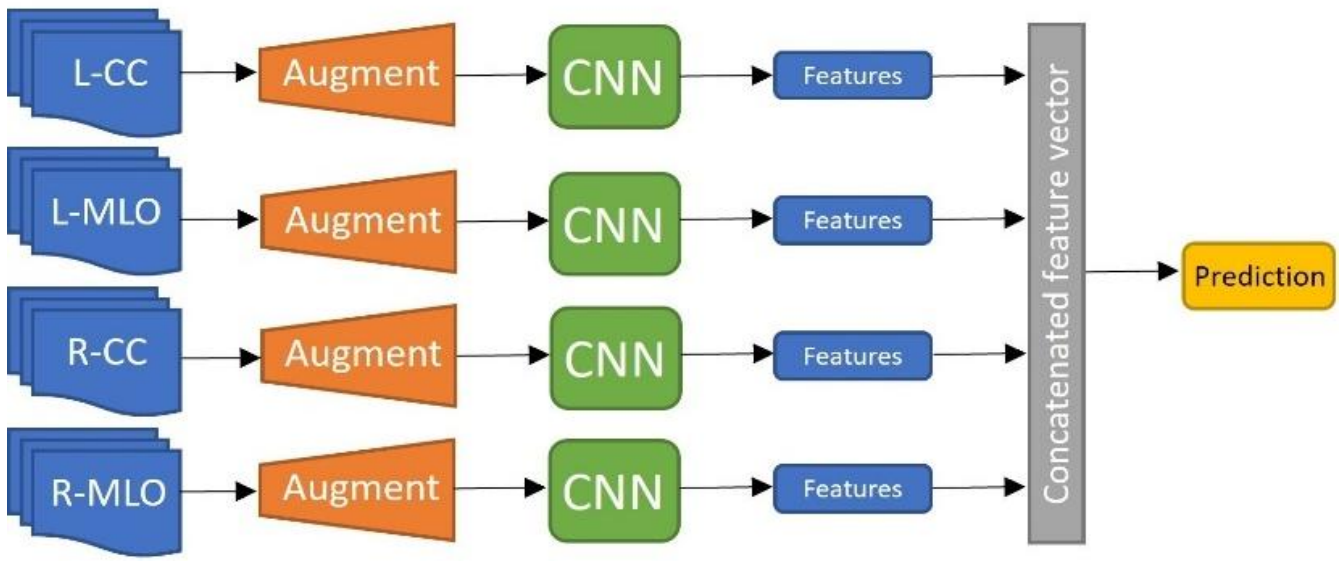

Fig. 3: MVFF CNN methodology [68].

**TABLE V:** LIST OF ISSUES ENCOUNTERED DURING RE-IMPLEMENTATION OF [66] AND ASSUMPTIONS/WORKAROUNDS MADE.

| # | Issue | Assumption / Workaround |
|---|---|---|
| 1 | The number of abnormal ROIs shown in the paper (7277) and those in the actual dataset vary (3568). This may be due to the reason that the authors accessed the CBIS-DDSM dataset from a source other than The Cancer Imaging Archive (TCIA)*. | Since we could not find an alternative data source with the same number of samples as shown in the paper, we used the TCIA data source, which is the official standard data source for CBIS-DDSM [26].. |
| 2 | Obtaining the same number of augmented samples was difficult because of issue #1, but also due to the absence of the intervals of the values chosen in the ranges for augmentations. For example, rotations were done in the range from 45° up to 360°, but the interval between these limits was not provided. | We assumed a 15° interval between 45° up to 360° for rotation augmentations. |
| 3 | It is unclear whether the augmentations were performed on the training set or on the entire data. That is, whether the split into training, validation, and testing sets was done before or after the augmentations. | We assumed that the augmentations were done only on the training data. |
| 4 | The number of training epochs was not mentioned. | We assumed the training epochs to be 50 since further training did not reduce validation set loss. |
| 5 | The resolution of the patches used was not mentioned. | We assumed the patch resolution to be $128 \times 128 \times 3$ (height × width × no. of channels). |
| 6 | How the “benign without callback” class was handled was not mentioned. | We considered the “benign without callback” samples as “benign”. |
| 7 | Whether the data split between train, test, and validation was stratified by the distribution of labels was not mentioned. | We split the training data without stratification by label distribution. |
| 8 | The fine-tuned VGG-19 had certain trainable layers. However, the authors did not mention which layers were trainable. | We kept only the fully connected layers trainable because that is common practice for fine-tuning pretrained CNNs. |
| 9 | The optimizer used for training was not mentioned. | We assumed the Adam optimizer [120] with a learning rate of 1e-3. |

* TCIA CBIS-DDSM web URL: https://wiki.cancerimagingarchive.net/pages/viewpage.action?pageId=22516629

***Preprocessing***. The following preprocessing steps were applied to the ROI patches: rescaling, bilateral filtering, contrast enhancement, quality distortion techniques, etc. Further details on preprocessing, including the parameters for the aforementioned steps, were not provided in the paper.

***Data augmentation***. Patches from the mammograms were random rotations up to 90°, random vertical shifts, horizontal shifts, random zoom, and random shear in the range of 0.2. The size of the dataset was augmented to greater than seven times, hence, to meet that number, we augmented each image to three random rotations, two random zooms, a random vertical shift, a random horizontal shift, and a random shear.

***Method***. A separate, VGG-like model for each view was trained for pathology classification in the third stage using the patches from the corresponding views. From their experiments, it was found that the VGG-like CNN with 4 convolutional layers having 16, 32, 64, and 128 filters and 2×2 max pooling layers between them performed the best in the feature extraction stage. Features are extracted from each view by first training the individual CNNs on their corresponding views, and then a concatenated dataset is made using the extracted features (Fig. 3). In the paper, it was not mentioned whether the CNNs were trained in one go together or separately. The same goes for the final fully-connected classifier which took the concatenated feature vector as the input to obtain a pathology prediction. We will discuss these issues further in this sub-section. Our re-implementation comprised these three steps; a) train individual CNNs for each view separately, b) prepare concatenated feature vector, and c) train a fully-connected classifier for final prediction on the concatenated feature vector.

***Reported result comparison***. TABLE VI shows the comparison of the reported results with the attained results from our re-implementation. The results shown are from the predictions of the final fully-connected classification network using the final concatenated feature vector extracted from the four CNNs. The training history of the final classifier is also shown in Fig. 4.

**TABLE VI:** PERFORMANCE METRIC COMPARISON FOR THE MVFF MODEL (KHAN ET AL. [68]).

| | **Sensitivity** | **Specificity** | **AUC** | **Accuracy** |
| --- | --- | --- | --- | --- |
| Paper [68] | 81.8% | 70.3% | 76.9% | 76.2% |
| Our | 60.0% | 65.1% | 61.7% | 63.3% |

***Issues***. While we show the full list of problems in TABLE VII and the assumptions and workarounds we made, there were two main issues associated with the method in [68] . The first issue was very central to the idea of the paper of utilizing all four views for obtaining a prediction. Generally, the presence of an abnormality in one breast does not imply the same for the other breast. Due to this, utilizing all four views to obtain a single prediction would be incorrect. For example, L-CC and L-MLO may be malignant while R-CC and R-MLO may be benign.

However, in their implementation, all these four views were assumed to have the same associated pathology label. Moreover, it was found that less than 10% of all the unique patient IDs actually had all four views available in the dataset. The second issue was the lack of explanation for the training methodology of the entire model. Our re-implementation heavily relied on several assumptions with regard to how the individual CNNs and the final classifier were trained.

**TABLE VII:** LIST OF ISSUES ENCOUNTERED DURING RE-IMPLEMENTATION OF [68] AND ASSUMPTIONS/WORKAROUNDS MADE.

| # | **Issue** | **Assumption / Workaround** |
| --- | --- | --- |
| 1 | Utilizing all four views to obtain a single pathology prediction seemed conceptually flawed due to the independence of abnormality severity in the two breasts. Only 10% of all the unique patient IDs had all four views available. | - |
| 2 | The paper did not mention how the entire network was trained. When working with different data subsets (L-CC, L-MLO, R-CC, and R-MLO) two possibilities arise: i) four CNNs for each view were trained separately on corresponding subsets first, and then a final classifier model was trained on the combined feature vector obtained from the outputs of the four CNNs, and ii) all four CNNs and the final classifier were trained jointly. | We trained the four CNNs separately on the corresponding subsets and obtained a concatenated feature vector by passing all data samples through the trained four CNNs. Then, a fully-connected classifier network was trained on the concatenated feature vector to obtain the final predictions. |
| 3 | The case when a patient ID did not have mammograms from all four views was not discussed. | We trained the four CNNs using the corresponding views regardless of the patient IDs. |
| 4 | How the extracted patches from the mammograms were obtained was not described in the paper. | We assumed that the authors used the cropped images that are provided by the CBIS-DDSM database. |
| 5 | The paper mentioned the early stopping callback was used during model training; however, it did not specify if it was used for monitoring the accuracy or the loss. | We assumed that the early stopping was for validation loss. |
| 6 | How the “benign without callback” class was handled was not mentioned. | We considered the “benign without callback” samples as “benign”. |
| 7 | The parameters for the preprocessing of the patches were not provided. | We preprocessed the samples with suitable parameters using the provided operations. |
| 8 | During the testing of the model, it was unclear whether to use individual samples or samples from patients that had all four views (<10% of the entire data). This is because, in practice, one would use all four views of the same patient for the MVFF, however, this is not practical due to issue #1. | Initially, we selected the test set to have patients that had all four views. However, we could not provide performance metrics on the test data due to this issue, and the results reported from our re-implementation in TABLE VII are from the validation set from the concatenated feature vector which may have samples from different patients included as one entry in the vector. |
| 9 | A patience of 5 training epochs was used during training, however, this was too low and resulted in premature stopping of training. Moreover, whether the patience was for accuracy or loss was not mentioned. | We removed the patience callback. |
| 10 | Training the final fully-connected classifier for 100 epochs was not enough for convergence. | We increased the number of training epochs from 100 to 1000, which was where the validation loss stopped decreasing (Fig. 5). |

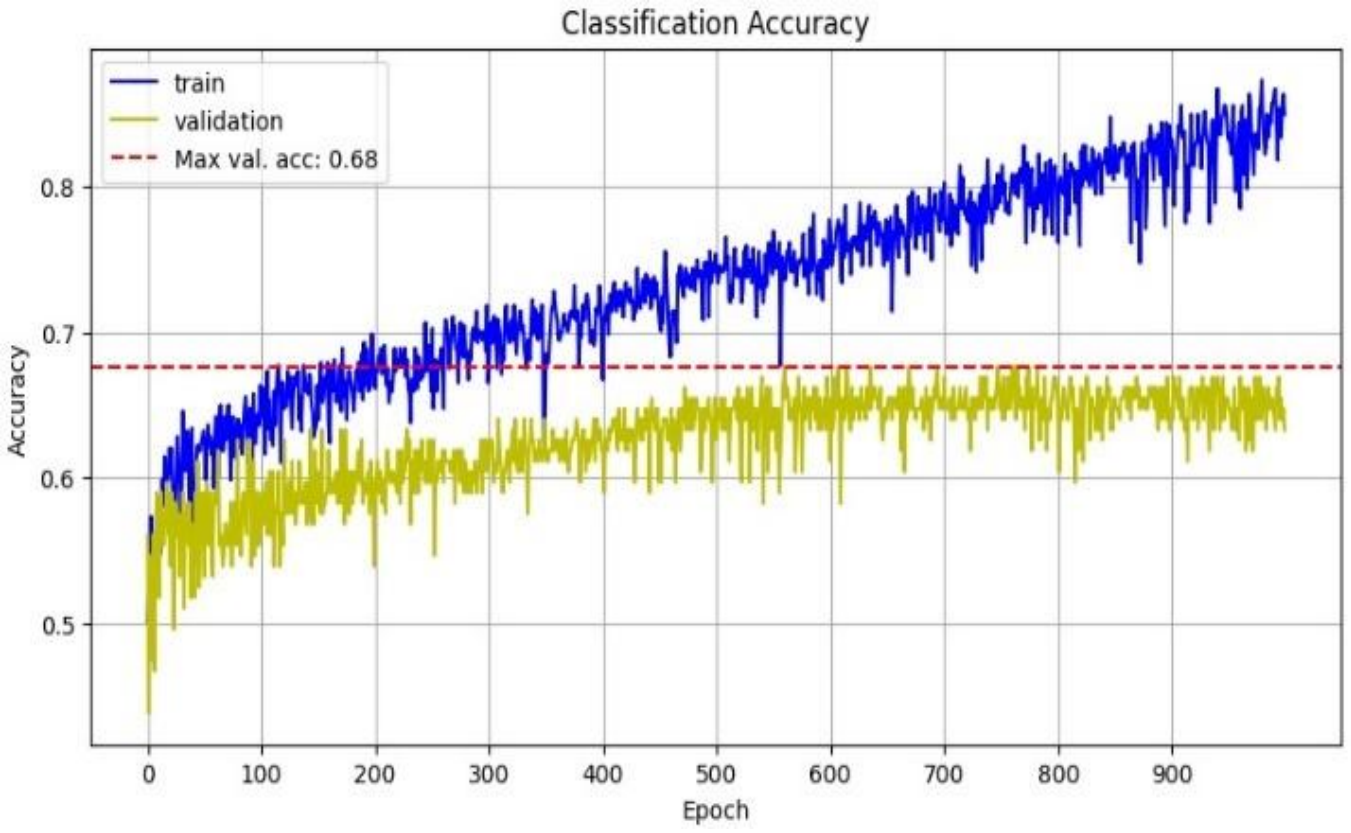

Fig. 4: Training history of the final classifier for the MVFF model.

## *C. Ragab et al. (2019)* [74]

Ragab et al. fine-tuned a pre-trained AlexNet to classify the pathology in CBIS-DDSM samples and connected the final fully-connected layer to an SVM [74].

***Preprocessing***. The input patches were enhanced using CLAHE.

***Data augmentation***. Data augmentation was done only through rotations in four orientations: 0°, 90°, 180°, and 270°, hence increasing the size of the dataset by 4 times.

***Method***. The pre-trained AlexNet was first fine-tuned on the CBIS-DDSM. Next, to train the SVM, the training features were obtained by passing the training samples through the trained AlexNet. Since the SVM is connected after the final layer that comprised only 2 nodes (each representing one class), the dimensionality of the computed features from the AlexNet was 2. A “medium Gaussian” kernel was used for the SVM.

***Reported result comparison***. TABLE VIII contains the results of our re-implementation compared to the reported results from the paper. Results from two approaches are shown: a) pre-split augmentation and b) post-split augmentation. The former refers to splitting the data into train and test sets after augmentation, while the latter refers to splitting the data first, then augmenting only the training set. This was done because the paper did not indicate which approach the authors had employed. As with other methods, a significant discrepancy between the reported metrics and ours can be noticed, which can be attributed to the missing details and assumptions made, that we shall discuss next.

***Issues***. The problems we faced during our re-implementation of [74] are enlisted in TABLE IX. We hypothesize that the SVM attached at the end of the AlexNet sets a new threshold for classification. Originally this threshold is 0.5 due to the Softmax activation, where the output probabilities are mapped between $[0, 1]$, following $f(x) = 1 - x$ since they are probabilities. To demonstrate this effect, we extracted the outputs from the 2-node fully-connected layer of the AlexNet which is fed to the SVM for training. The SVM finds a decision line that has the maximum width margin between two points from different classes, and this margin is measured orthogonally. It can be seen that the Softmax outputs are distributed along $f(x)$, and the SVM decision boundary separates the two-dimensional outputs with the maximum-width hyperplane, however, the point where this hyperplane intersects $f(x)$ is now set as the new threshold for classification for the model. This is shown in Fig. 5, where the decision space for the SVM is shown on the left, and the demonstration of the new threshold being set is shown on the right. Ragab et al. found the best optimal threshold that separated the outputs of the AlexNet probabilities best using an SVM, however, this could be done by a linear search between 0 and 1. We believe that using a flexible kernel SVM would be better suited for separating multi-dimensional data output from the penultimate fully-connected layer rather than the final fully-connected layer, which avoids simplifying the SVM classification as a problem of merely finding the best classification threshold.

**TABLE VIII:** PERFORMANCE METRIC COMPARISON (RAGAB ET AL. [74]).

| | **Sensitivity** | **Specificity** | **AUC** | **Accuracy** |
| --- | --- | --- | --- | --- |
| **Paper** | 86.2% | 87.7% | 94.0% | 81.8% |
| **Ours (pre-split augmentation)** | 64.2% | 73.7% | 69.0% | 69.3% |
| **Ours (post-split augmentation)** | 61.5% | 67.0% | 63.0% | 63.4% |

**TABLE IX:** LIST OF ISSUES ENCOUNTERED DURING RE-IMPLEMENTATION OF [74] AND ASSUMPTIONS/WORKAROUNDS MADE.

| # | **Issue** | **Assumption / Workaround** |
| --- | --- | --- |
| 1 | The SVM connected at the end of the AlexNet, rather than learning to classify features, learns to find the optimal threshold for classification since it operates on the two-dimensional output probabilities from the AlexNet. | - |
| 2 | During model training, we noticed that the paper mentioned number of epochs (20) was not enough to reach the point where the model stopped learning. | We increased the number of training epochs to 100. |
| 3 | The paper mentioned “fine”, “medium”, and “coarse” Gaussian kernels for the SVM, however, it did not provide an explanation for the meaning behind them. | We assumed that fine, medium, and coarse referred to an increasing number of standard deviations for the Gaussian kernel function. Therefore, fine meant a sharp Gaussian, whereas coarse meant a blunt Gaussian. |
| 4 | The values of the standard deviations for the “fine”, “medium” and “coarse” Gaussian kernels were not provided. | We assumed the best performing medium Gaussian’s standard deviation to be 0.1. |
| 5 | The TensorFlow distribution did not have an ImageNet pre-trained model available. | We used the pre-trained AlexNet found in PyTorch*. |
| 6 | In the paper, there was a conflict in the number of fully-connected layers for the AlexNet shown in Fig. 6 and Fig. 7, showing one and three fully-connected layers respectively. | We assumed that the number of fully-connected layers was three, since it allowed the model to fine-tune better in our experiments over just one fully-connected layer. |
| 7 | How the “benign without callback” class was handled was not mentioned. | We considered the “benign without callback” samples as “benign”. |

* PyTorch’s ImageNet pre-trained AlexNet: https://pytorch.org/hub/pytorch_vision_alexnet/

## *D. Sajid et al.*[77]

Sajid et al. [77] used CNN features boosted with two handcrafted features; Histogram of Gradients (HOG) and Local

Binary Pattern (LBP). They used a “compact” version of the VGG-19 architecture with only eight layers – by adding two fully-connected layers after repeating a combination of 3×3 convolutions and 2×2 max pooling thrice.

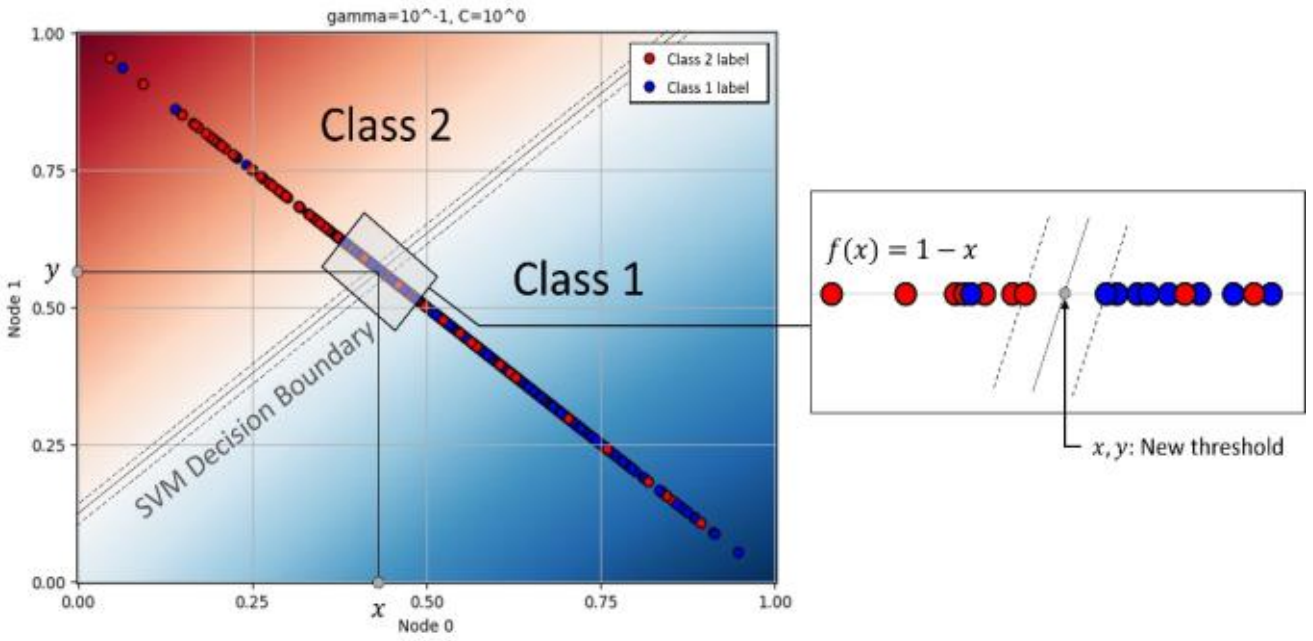

Fig. 5: AlexNet-SVM decision space and the new classification threshold.

***Preprocessing***. The authors converted the original CBIS-DDSM DICOM full mammograms to the PNG format with a resolution of 255×255, keeping a 80-20 split of training and testing. No validation set was used.

***Data augmentation***. No data augmentation was performed. The authors also mentioned that in their experiments with transfer learning on larger models like VGG16, ResNet50, InceptionResNetV1, etc., there was no improvement of results using data augmentation techniques like histogram equalization, rotation, and flipping.

***Method***. Their method relies on combining handcrafted features (HOG and LBP) with deep features extracted by the proposed cVGG model. While not explicitly stated in the paper, the cVGG model was trained in isolation from the other handcrafted features and then the trained model was used as a deep feature extractor in conjunction with the other feature extraction methods. This is shown in Fig. 6.

***Reported result comparison.*** TABLE X shows the results we obtained in comparison to those reported in the paper. There is a discrepancy in the test accuracy that we achieved with that reported in the paper, and it can be easily attributed to a number of missing details which would have been instrumental in better re-implementation.

**TABLE X:** PERFORMANCE METRIC COMPARISON (SAJID ET. AL.[77]).

| | Sensitivity | Specificity | AUC | Accuracy |
|---|---|---|---|---|
| **Paper** | - | - | - | 0.91% |
| **Ours** | 0.53% | 0.70% | 0.61% | 0.63% |

***Issues***.

The list of problems we encountered are enlisted in TABLE XI.

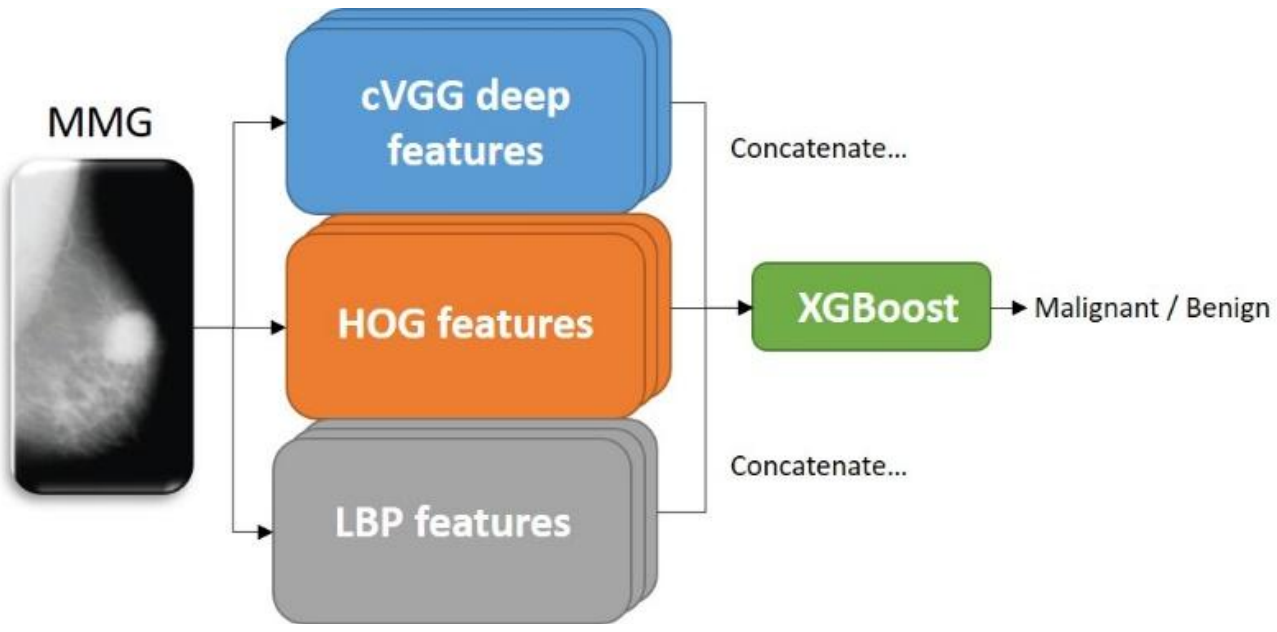

Fig. 6: Overview of the method proposed by Sajid et al. [77].

**TABLE XI:** LIST OF ISSUES ENCOUNTERED DURING RE-IMPLEMENTATION OF [77] AND ASSUMPTIONS/WORKAROUNDS MADE.

| # | Issue | Assumption / Workaround |
|---|---|---|
| 1 | There was no mention of handling samples for mass and calcification separately. | We assumed that the model was trained to predict on both categories of scans. |
| 2 | General training settings and hyperparameters like learning rate, optimizer, batch size, number of epochs, etc., were not mentioned for the training of the proposed cVGG (compact VGG). | We assumed a batch size of 32, learning rate of 0.001, and Adam as the optimizer. The model was trained for 10 epochs as there was no further decrease in training loss. |
| 3 | For HOG features, 16×16 cells per block and 16×16 pixels per cell requires the passed in image to be atleast 256x256, whilst it was mentioned that the images were resized to 255x255. Moreover, number of orientations and the block norm method was not mentioned. | To get around this, we used 15x15 cells per block and 15x15 pixels per cell. We used 9 orientations and ‘L2-Hys’ as the block norm. |
| 4 | It was unclear for LBP features what number of circularly symmetric neighbor set points (P) and radius of circle (R) was used. | Radius of circle (R) was set to 3, and the number of circularly symmetric neighbor set points (P) to 24 (eight times the radius) as is the standard. |
| 5 | It was unclear how well the cVGG fit on the training data without the use of other handcrafted features. | As soon as we saw the training loss plateauing, we stopped the training procedure. |
| 6 | Hyperparameters of XGBoost and other traditional ML models were not specified. | Default hyperparameters for XGBoost were used [121]. |

## V. DISCUSSION

In this section, we discuss practical issues associated with previous work in the literature using the CBIS-DDSM database for BCa pathology classification. These problems were compiled through our attempt to re-implement previously proposed methods. We discuss a) how the order of data splitting and augmentation can significantly affect model performance on validation data, b) the extent of information loss when full mammograms used as input to a CNN, c) how the ROI context affects model performance, d) the difference in training stability between static and dynamic augmentation regimes, and e) the importance of held-out test sets.

### *A. Post-split vs. pre-split augmentation*

In deep learning, data augmentation plays a pivotal role in building highly generalizable models. This is because neural networks require excess data to prevent them from memorizing training data which leads to overfitting or high variance. However, it is important that data augmentation is performed only on training data after data is split into training and testing sets. If data is augmented before spliting, it can lead to correlated training and testing/validation data. Consider a scenario with three data samples in data $D: \{x_1, x_2, x_3\}$ with corresponding classification labels $y: \{y_1, y_2, y_3\}$. We apply an augmentation function $f(D)$ that increases the size of $D$ by a factor of three, i.e., $f(D) = \{x_1, x_1^1, x_1^2, x_2, x_2^1, x_2^2, x_3, x_3^1, x_3^2\}$, where the superscript indicates the ID of the augmented samples. By splitting $D$ into training set $D_{train}$ and testing set $D_{test}$ through random sampling with an 80:20 ratio, we obtain $D_{train} = \{x_1, x_1^2, x_2^1, x_2^2, x_3, x_3^1, x_3^2\}$ and $D_{test} = \{x_1^1, x_2\}$. When a model $M$ is trained on $D_{train}$ and tested on $D_{test}$, during testing, it will encounter similar samples in $D_{test}$ that were already seen in $D_{train}$. In this instance, sample $x_1^1 \in D_{test}$ is highly correlated to $x_1, x_1^2 \in D_{train}$, and $x_2 \in D_{test}$ to $x_2^1, x_2^2 \in D_{train}$. In such a scenario, $M$ is able to discriminate samples in the test set accurately to the injection of correlated features from the training set, arising from pre-split augmentation (augmenting data before splitting to train, validation, and test sets). However, when given a decorrelated set of input data, $M$ underperforms, showing worse performance across different metrics.

We demonstrated this phenomenon by training a VGG-16 with randomly initialized weights on the CBIS-DDSM dataset. We trained the model twice – first using pre-split augmentation, where we augmented the entire data first (“pre”-split) and then split into training and validation sets, and second using post-split augmentation, where we augmented only the training set after splitting data (“post”-split) into training and validation. We obtained 1800×1800 ROI-centered patches from the CBIS-DDSM mammograms, and the augmentations performed were rotations in 0°, 90°, 180°, and 270° combined with 1x, 1.3x, and 1.8x zoom. In both scenarios, we performed data balancing by undersampling the majority class. The validation split ratio was set to 0.1. A held-out test set was not created as it would be unnecessary for the purposes of this experiment. We used the Adam optimizer with a learning rate of 1e-4, keeping all other hyperparameters default using the TensorFlow-Keras distribution. We show the results of this experiment in Fig. 7. It can be clearly seen that the pre-split augmentation method achieves 82% maximum validation accuracy, an increase of 10% from that of the post-split augmentation method, which achieves only 72%. This behavior is reflected in the model losses as well, where post-split augmentation loss continues to grow as compared to the pre-split augmentation loss. This experiment proves the need to disclose the exact order of data splitting and augmentation since it can lead to a drastic difference in model performance.

Based on our analysis of the literature on classification methods, we show in TABLE XII whether the authors chose to do post-split or pre-split augmentation. In the cases where this was not explicitly mentioned, we investigated further by checking the number of samples in the data splits and classified them as “suspected” pre-split or “suspected” post-split. For example, with a test set split percentage of 10%, if the number of test samples is more than 10% of the training data available in CBIS-DDSM, then it is highly likely that the authors did pre-split augmentation. To corroborate the aforementioned results from our experiment, we also show the average test accuracy they achieved. It can be seen that declared and suspected pre-split methods have much higher average test accuracy as compared to declared and suspected post-split methods.

## *B. Information loss due to full mammogram input*

Some approaches in the literature work for BCa pathology classification using the CBIS-DDSM database make use of the raw full mammogram as input to the CNN network [79–82,85,86,90]. We argue that doing so results in significant information loss, since a typical full mammogram is of size 3100×5200, and the image input dimensions for most CNNs is less than 224×224. Confounding this problem is the area of the ROI which is usually less than 5% of the entire mammogram. Using Peak Signal-To-Noise Ratio (PSNR) [122], we saw that a full mammogram of dimensions 5086×3166, when resized to 224×224 using nearest neighbor interpolation, results in a PSNR of 31.66 dB which is very low in an image compression setting. Further, we demonstrate the results of using the same experiment of the post-split scenario from subsection A, but using full mammograms in Fig. 8. The model was trained with early stopping (monitoring validation loss) and a patience of 25 epochs. It can be seen that the maximum validation accuracy is much lower (67%) as compared to using the ROI patches (from Fig. 7). Through this experiment, we recommend that practitioners do not make use of the resized full CBIS-DDSM mammogram as input for classification to the CNN, and that any existent method can benefit from utilizing only the patches, unless there is a dependence of full mammograms in the method. The same has also been suggested before [83].

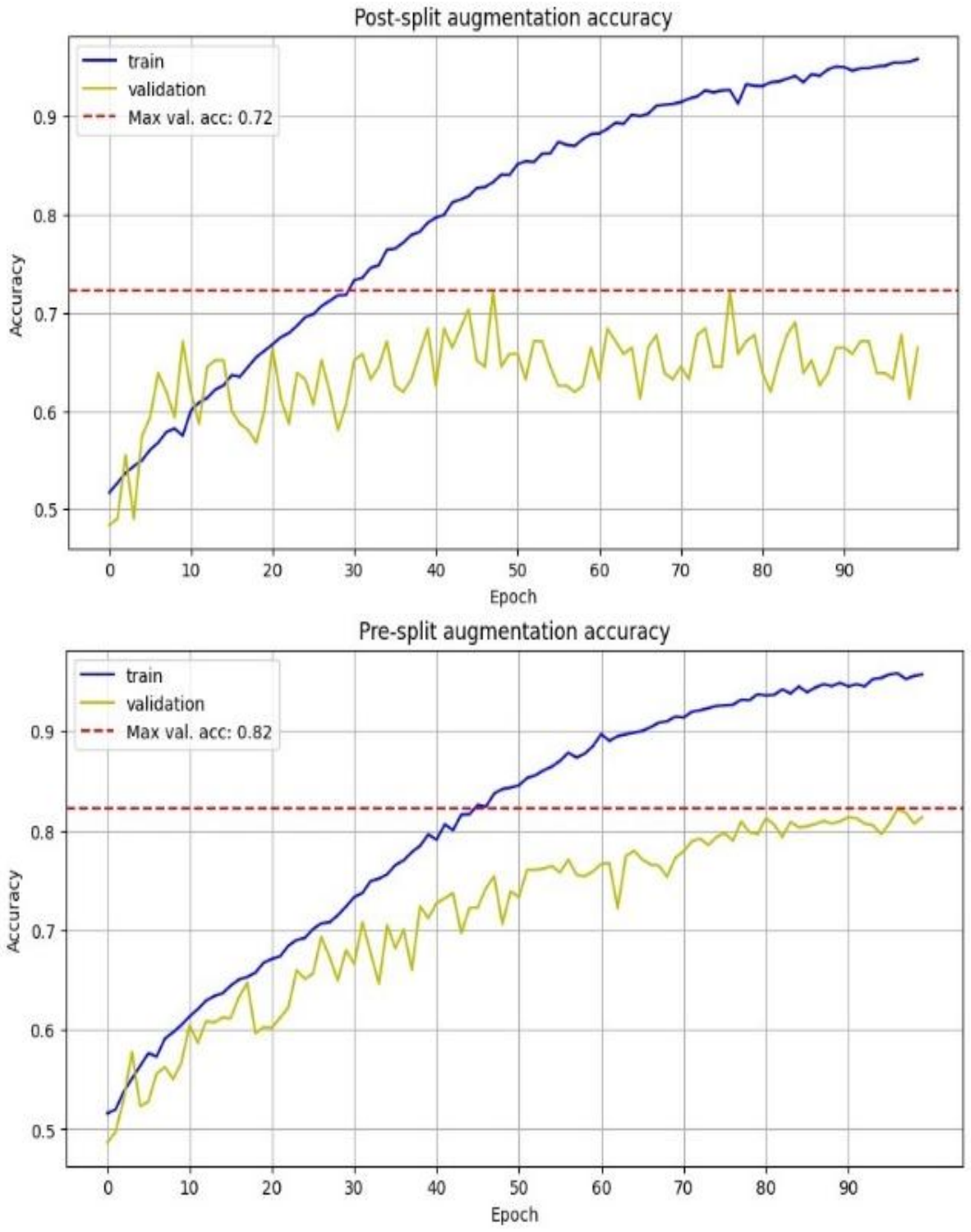

Fig. 7: Comparison of VGG-16 performance in pre-split and post-split augmentation scenarios. Left: Post-split augmentation accuracy, right: pre-split augmentation accuracy.

**TABLE XII:** AVERAGE TEST ACCURACY OBTAINED BY PREVIOUSLY PROPOSED BCA PATHOLOGY CLASSIFICATION METHODS BASED ON THE ORDER OF DATA SPLITTING AND AUGMENTATION.

| | Declared pre-split | Suspected pre-split | Declared post-split | Suspected post-split |
|---|---|---|---|---|
| **Refs** | [62,78,88,90] | [74,79] | [63,66,81,89] | [68,70,80,83,86] |
| **Test accuracy** | 0.94 ± 0.06 | 0.9 ± 0.04 | 0.84 ± 0.07 | 0.832 ± 0.07 |

### *C. Neighborhood size optimization*

The size of the cropped ROIs from the CBIS-DDSM database was rarely discussed in previous work (TABLE III). The main reason behind this is the provision of cropped images associated with each mammogram in the CBIS-DDSM database which is readily used by most approaches. In this subsection, we explore the impact of the context size around a suspicious ROI lesion on model performance in the CBIS-DDSM database. By context size, we refer to the cropping window size in which the ROI is centered. This was recently explored in our work [123], where we found the optimal ROI window size to be between 500×500 and 700×700 for most evaluation metrics. An ensemble CNN model was used, and the maximum validation accuracy across different neighborhood sizes was obtained. An “inverted U” shape could be seen where both higher and lower neighborhood sizes were detrimental to model performance, with the optimal resolution at 600×600. Rather than using pixel measurements, a more generalized form of this optimization is to find the best proportion of the lesion area in the ROI window. We recommend that practitioners perform this optimization search for all mammography databases wherein an ROI is extracted.

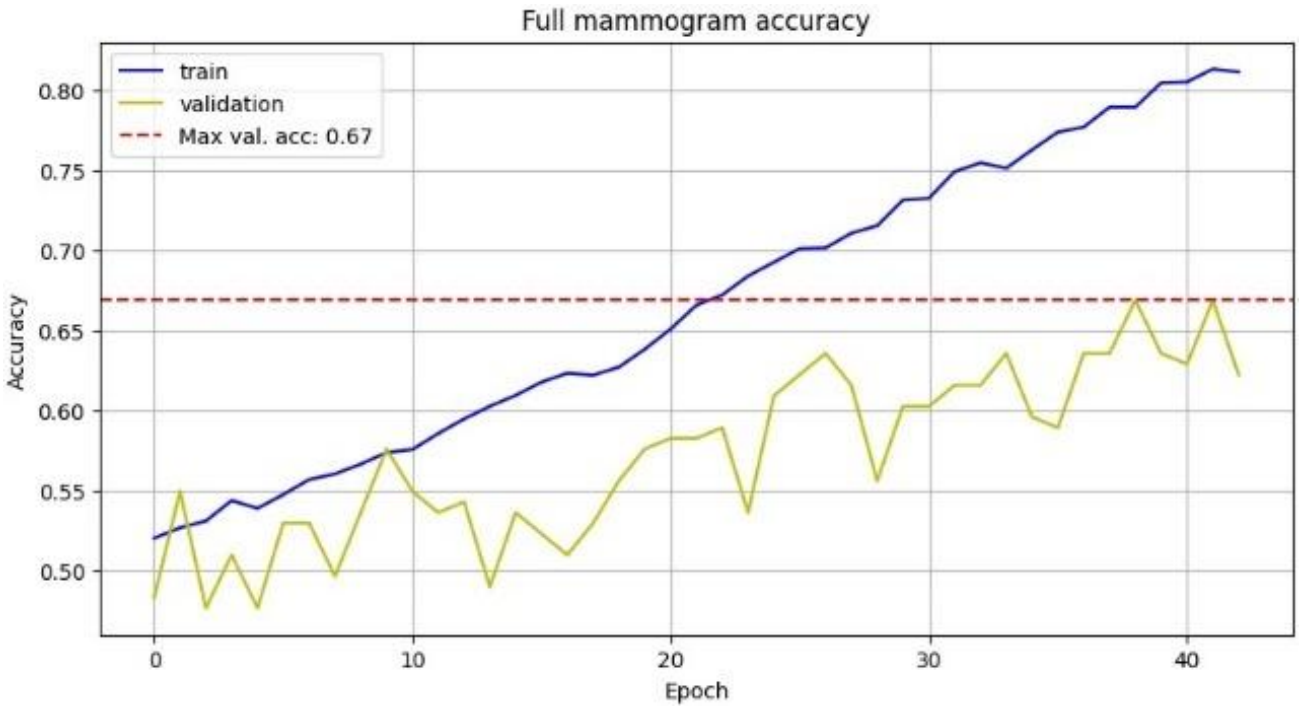

Fig. 8: Full mammogram VGG-16 training accuracy.

### *D. Static augmentation vs. dynamic augmentation*

The way data augmentation is performed is important. There are two main strategies – augmenting data before training (which we call “static”), and augmenting data during training (which we call “dynamic”). In static augmentation, several random transformations are performed, such as rotation, shearing, shifting, noise injection, blurring, etc. to increase the size of the training data before fitting a model. The same transformations go for dynamic augmentation; however, the effective size of training data is significantly bigger than if it were augmented statically. This is because dynamic augmentations randomly augment data during the course of model training, i.e., a new randomly augmented dataset is obtained from the base data at the start of every epoch. In this, the model never sees the same image twice during training, resulting in much more stabilized training with a lower risk of overfitting. The lower risk of overfitting arises from the model’s inability to simply memorize a set of training data, as is the case in static augmentations. This was shown in our experiments from previous work [123], where an ensemble CNN was fit to the CBIS-DDSM database with patches from varying context sizes.

### *E. Held-out test sets*

Held-out test sets are important to avoid building models that overfit to a test set, as these models may perform poorly when deployed. A model can overfit to a test set when its hyperparameters are tuned based on its performance on a test set, thus making it adapt to the data which should be treated as “unseen”. A validation set helps in this regard – by optimizing hyperparameters on a validation set, and finally testing the model performance on a test set, the true model performance can be estimated. During our review of related work, although the majority of the methods did form a held-out test set from the data [66,68,70,74,78,79,86–88,90] we came across to several methods that did not [80–83,85,89,109].

All the previously described practical issues are associated to the missing details of the re-implemented methods which led us to implementation assumptions (TABLE V, VII, IX and XI). Although those methods include information which initiate their reproducibility (compared to similar non-code sharing methods), we notice that the lack of many critical details can result in lower accuracies compared to the reported ones in the papers (TABLE IV, VI, VIII and X). It should be noted that the methods are published in high quality journals which indicates that the implementation details were examined by highly experienced reviewers, but they were not included in the manuscripts. The steps that were made in data sharing with the creation of public databases like the CBIS-DDSM are crucial for advancing the ML applications in the breast cancer field. However, as noticed in this study, sharing the details of the published methods will further enhance this progress; any new method can be compared to all its’ previous methods using the same or different dataset. Finally, it will initiate a complementary education of the research community.

In some sense, this review is limited by the missing details of the methods shown in Section IV. Having an associated code repository for each method would have allowed for more robust comparisons and assessments of reproducibility. Future work can focus on taking a similar direction to encourage reproduction of published literature in datasets other than CBIS-DDSM, e.g. DDSM, MIAS, etc.

## VI. CONCLUSIONS

Breast cancer detection using ML and mammography is a well-established field. In this survey, we provide a comprehensive review of machine learning approaches for mammographic breast cancer screening by focusing on the CBIS-DDSM dataset and make attempts to re-implement several of them. Additionally, we discuss practical issues that we found across the literature work in this domain. Although researchers through years of development aim to advance the domain, there are significant challenges with the reproducibility of current methods. This could be overcome by promoting code-sharing and implementation details, which eventually will create a chain reaction effect in advancement of clinical utility of ML applications for breast cancer diagnosis and prognosis.

# REFERENCES

[1] R.L. Siegel, K.D. Miller, N.S. Wagle, A. Jemal, Cancer statistics, 2023, CA Cancer J Clin 73 (2023) 17–48. https://doi.org/10.3322/CAAC.21763.

[2] C.D. Lehman, R.F. Arao, B.L. Sprague, J.M. Lee, D.S.M. Buist, K. Kerlikowske, L.M. Henderson, T. Onega, A.N.A. Tosteson, G.H. Rauscher, D.L. Miglioretti, National Performance Benchmarks for Modern Screening Digital Mammography: Update from the Breast Cancer Surveillance Consortium, Https://Doi.Org/10.1148/Radiol.2016161174 283 (2016) 49–58. https://doi.org/10.1148/RADIOL.2016161174.

[3] P.C. Gøtzsche, K.J. Jørgensen, Screening for breast cancer with mammography, Cochrane Database of Systematic Reviews 2013 (2013). https://doi.org/10.1002/14651858.CD001877.PUB5/MEDIA/CDSR/CD001877/IMAGE_N/NCD001877-CMP-001-21.PNG.

[4] E. Tohno, E. Ueno, H. Watanabe, Ultrasound screening of breast cancer, Breast Cancer 16 (2009) 18–22. https://doi.org/10.1007/S12282-008-0082-8/METRICS.

[5] M. Morrow, J. Waters, E. Morris, MRI for breast cancer screening, diagnosis, and treatment, Lancet 378 (2011) 1804–1811. https://doi.org/10.1016/S0140-6736(11)61350-0.

[6] M. Veta, J.P.W. Pluim, P.J. Van Diest, M.A. Viergever, Breast cancer histopathology image analysis: A review, IEEE Trans Biomed Eng 61 (2014) 1400–1411. https://doi.org/10.1109/TBME.2014.2303852.

[7] A. Jalalian, S.B.T. Mashohor, H.R. Mahmud, M.I.B. Saripan, A.R.B. Ramli, B. Karasfi, Computer-aided detection/diagnosis of breast cancer in mammography and ultrasound: a review, Clin Imaging 37 (2013) 420–426. https://doi.org/10.1016/J.CLINIMAG.2012.09.024.

[8] P.H. Tsui, C.K. Yeh, C.C. Chang, Y.Y. Liao, Classification of breast masses by ultrasonic Nakagami imaging: a feasibility study, Phys Med Biol 53 (2008) 6027. https://doi.org/10.1088/0031-9155/53/21/009.

[9] Y. Lei, X. He, J. Yao, T. Wang, L. Wang, W. Li, W.J. Curran, T. Liu, D. Xu, X. Yang, Breast tumor segmentation in 3D automatic breast ultrasound using Mask scoring R-CNN, Med Phys 48 (2021) 204–214. https://doi.org/10.1002/MP.14569.

[10] W. Teh, A.R.M. Wilson, The role of ultrasound in breast cancer screening. A consensus statement by the European Group for Breast Cancer Screening, Eur J Cancer 34 (1998) 449–450. https://doi.org/10.1016/S0959-8049(97)10066-1.

[11] B. Reig, L. Heacock, K.J. Geras, L. Moy, Machine Learning in Breast MRI, J Magn Reson Imaging 52 (2020) 998. https://doi.org/10.1002/JMRI.26852.

[12] M.A. Aswathy, M. Jagannath, Detection of breast cancer on digital histopathology images: Present status and future possibilities, Inform Med Unlocked 8 (2017) 74–79. https://doi.org/10.1016/J.IMU.2016.11.001.

[13] A. Hosny, C. Parmar, J. Quackenbush, L.H. Schwartz, H.J.W.L. Aerts, Artificial intelligence in radiology, Nature Reviews Cancer 2018 18:8 18 (2018) 500–510. https://doi.org/10.1038/s41568-018-0016-5.

[14] D.S.W. Ting, Y. Liu, P. Burlina, X. Xu, N.M. Bressler, T.Y. Wong, AI for medical imaging goes deep, Nature Medicine 2018 24:5 24 (2018) 539–540. https://doi.org/10.1038/s41591-018-0029-3.

[15] S. Batchu, F. Liu, A. Amireh, J. Waller, M. Umair, A Review of Applications of Machine Learning in Mammography and Future Challenges, Oncology 99 (2021) 483–490. https://doi.org/10.1159/000515698.

[16] L.J. Brattain, B.A. Telfer, M. Dhyani, J.R. Grajo, A.E. Samir, Machine learning for medical ultrasound: status, methods, and future opportunities, Abdom Radiol (NY) 43 (2018) 786–799. https://doi.org/10.1007/S00261-018-1517-0.

[17] J. Witowski, L. Heacock, B. Reig, S.K. Kang, A. Lewin, K. Pysarenko, S. Patel, N. Samreen, W. Rudnicki, E. Łuczyńska, T. Popiela, L. Moy, K.J. Geras, Improving breast cancer diagnostics with deep learning for MRI, Sci Transl Med 14 (2022). https://doi.org/10.1126/SCITRANSLMED.ABO4802/SUPPL_FILE/SCITRANSLMED.ABO4802_MDAR_REPRODUCIBILITY_CHECKLIST.PDF.

[18] J. van der Laak, G. Litjens, F. Ciompi, Deep learning in histopathology: the path to the clinic, Nat Med 27 (2021) 775–784. https://doi.org/10.1038/S41591-021-01343-4.

[19] A.D. Lauritzen, A. Rodríguez-Ruiz, M.C. von Euler-Chelpin, E. Lynge, I. Vejborg, M. Nielsen, N. Karssemeijer, M. Lillholm, An Artificial Intelligence-based Mammography Screening Protocol for Breast Cancer: Outcome and Radiologist Workload, Radiology 304 (2022) 41–49. https://doi.org/10.1148/RADIOL.210948.

[20] J.L. Raya-Povedano, S. Romero-Martín, E. Elías-Cabot, A. Gubern-Mérida, A. Rodríguez-Ruiz, M. Álvarez-Benito, AI-based Strategies to Reduce Workload in Breast Cancer Screening with Mammography and Tomosynthesis: A Retrospective Evaluation, Radiology 300 (2021) 57–65. https://doi.org/10.1148/RADIOL.2021203555.

[21] A. Rimmer, Radiologist shortage leaves patient care at risk, warns royal college, BMJ 359 (2017) j4683. https://doi.org/10.1136/BMJ.J4683.

[22] P. Machado, J.R. Eisenbrey, M. Stanczak, B.C. Cavanaugh, L.M. Zorn, F. Forsberg, Ultrasound Detection of Microcalcifications in Surgical Breast Specimens, Ultrasound Med Biol 44 (2018) 1286–1290. https://doi.org/10.1016/J.ULTRASMEDBIO.2018.02.009.

[23] S.S. Aboutalib, A.A. Mohamed, W.A. Berg, M.L. Zuley, J.H. Sumkin, S. Wu, Deep learning to distinguish recalled but benign mammography images in breast cancer screening, Clinical Cancer Research 24 (2018) 5902–5909. https://doi.org/10.1158/1078-0432.CCR-18-1115/352989/P/DEEP-LEARNING-TO-DISTINGUISH-RECALLED-BUT-BENIGN.

[24] D. Killock, AI outperforms radiologists in mammographic screening, Nature Reviews Clinical Oncology 2020 17:3 17 (2020) 134–134. https://doi.org/10.1038/s41571-020-0329-7.

[25] M. Heath, K. Bowyer, D. Kopans, P. Kegelmeyer, R. Moore, K. Chang, S. Munishkumaran, Current Status of the Digital Database for Screening Mammography, (1998) 457–460. https://doi.org/10.1007/978-94-011-5318-8_75.

[26] R.S. Lee, F. Gimenez, A. Hoogi, K.K. Miyake, M. Gorovoy, D.L. Rubin, A curated mammography data set for use in computer-aided detection and diagnosis research, Scientific Data 2017 4:1 4 (2017) 1–9. https://doi.org/10.1038/sdata.2017.177.

[27] W.B. Yoon, J.E. Oh, E.Y. Chae, H.H. Kim, S.Y. Lee, K.G. Kim, Automatic Detection of Pectoral Muscle Region for Computer-Aided Diagnosis Using MIAS Mammograms, Biomed Res Int 2016 (2016). https://doi.org/10.1155/2016/5967580.

[28] I.C. Moreira, I. Amaral, I. Domingues, A. Cardoso, M.J. Cardoso, J.S. Cardoso, INbreast: toward a full-field digital mammographic database, Acad Radiol 19 (2012) 236–248. https://doi.org/10.1016/J.ACRA.2011.09.014.

[29] J.J. Jeong, B.L. Vey, A. Bhimireddy, T. Kim, T. Santos, R. Correa, R. Dutt, M. Mosunjac, G. Oprea-Ilies, G. Smith, M. Woo, C.R. McAdams, M.S. Newell, I. Banerjee, J. Gichoya, H. Trivedi, The EMory BrEast imaging Dataset (EMBED): A Racially Diverse, Granular Dataset of 3.4 Million Screening and Diagnostic Mammographic Images, Radiol Artif Intell 5 (2023). https://doi.org/10.1148/RYAI.220047.

[30] V.M. Rao, D.C. Levin, L. Parker, B. Cavanaugh, A.J. Frangos, J.H. Sunshine, How widely is computer-aided detection used in screening and diagnostic mammography?, J Am Coll Radiol 7 (2010) 802–805. https://doi.org/10.1016/J.JACR.2010.05.019.

[31] A.B. Levine, C. Schlosser, J. Grewal, R. Coope, S.J.M. Jones, S. Yip, Rise of the Machines: Advances in Deep Learning for Cancer Diagnosis, Trends Cancer 5 (2019) 157–169. https://doi.org/10.1016/J.TRECAN.2019.02.002.

[32] L. Abdelrahman, M. Al Ghamdi, F. Collado-Mesa, M. Abdel-Mottaleb, Convolutional neural networks for breast cancer detection in mammography: A survey, Comput Biol Med 131 (2021). https://doi.org/10.1016/J.COMPBIOMED.2021.104248.

[33] P. Oza, P. Sharma, S. Patel, P. Kumar, Deep convolutional neural networks for computer-aided breast cancer diagnostic: a survey, Neural Comput Appl 34 (2022) 1815–1836. https://doi.org/10.1007/S00521-021-06804-Y.

[34] A. Khamparia, S. Bharati, P. Podder, D. Gupta, A. Khanna, T.K. Phung, D.N.H. Thanh, Diagnosis of breast cancer based on modern mammography using hybrid transfer learning, Multidimens Syst Signal Process 32 (2021) 747–765. https://doi.org/10.1007/S11045-020-00756-7.

[35] M. Kashif, K.R. Malik, S. Jabbar, J. Chaudhry, Application of machine learning and image processing for detection of breast cancer, Innovation in Health Informatics: A Smart Healthcare Primer (2020) 145–162. https://doi.org/10.1016/B978-0-12-819043-2.00006-X.

[36] S. Aymaz, A new framework for early diagnosis of breast cancer using mammography images, Neural Comput Appl 36 (2024) 1665–1680. https://doi.org/10.1007/S00521-023-09156-X/METRICS.

[37] P.M.M. Rao, S.K. Singh, A. Khamparia, B. Bhushan, P. Podder, Multi-Class Breast Cancer Classification Using Ensemble of Pretrained models and Transfer Learning, Curr Med Imaging 18 (2021) 409–416. https://doi.org/10.2174/1573405617666210218101418.

[38] M.M. Alshammari, A. Almuhanna, J. Alhiyafi, Mammography Image-Based Diagnosis of Breast Cancer Using Machine Learning: A Pilot Study, Sensors 2022, Vol. 22, Page 203 22 (2021) 203. https://doi.org/10.3390/S22010203.

[39] K. Atrey, B.K. Singh, N.K. Bodhey, Multimodal classification of breast cancer using feature level fusion of mammogram and ultrasound images in machine learning paradigm, Multimed Tools Appl 83 (2024) 21347–21368. https://doi.org/10.1007/S11042-023-16414-6/METRICS.

[40] Z. Zhu, S.H. Wang, Y.D. Zhang, A Survey of Convolutional Neural Network in Breast Cancer, Comput Model Eng Sci 136 (2023) 2127. https://doi.org/10.32604/CMES.2023.025484.

[41] A. Al Nahid, Y. Kong, Involvement of Machine Learning for Breast Cancer Image Classification: A Survey, Comput Math Methods Med 2017 (2017). https://doi.org/10.1155/2017/3781951.

[42] A.C. of Radiology, C.J. D’Orsi, E.A. Sickles, E.B. Mendelson, E.A. Morris, ACR BI-RADS Atlas: breast imaging reporting and data system; mammography, ultrasound, magnetic resonance imaging, follow-up and outcome monitoring, data dictionary, ACR, American College of Radiology, 2013.

[43] M. Nasser, U.K. Yusof, Deep Learning Based Methods for Breast Cancer Diagnosis: A Systematic Review and Future Direction, Diagnostics (Basel) 13 (2023). https://doi.org/10.3390/DIAGNOSTICS13010161.

[44] M. Yusoff, T. Haryanto, H. Suhartanto, W.A. Mustafa, J.M. Zain, K. Kusmardi, Accuracy Analysis of Deep Learning Methods in Breast Cancer Classification: A Structured Review, Diagnostics 2023, Vol. 13, Page 683 13 (2023) 683. https://doi.org/10.3390/DIAGNOSTICS13040683.

[45] V. Nemade, S. Pathak, A.K. Dubey, A Systematic Literature Review of Breast Cancer Diagnosis Using Machine Intelligence Techniques, Archives of Computational Methods in Engineering 2022 29:6 29 (2022) 4401–4430. https://doi.org/10.1007/S11831-022-09738-3.

[46] S.M. Shah, R.A. Khan, S. Arif, U. Sajid, Artificial intelligence for breast cancer analysis: Trends & directions, Comput Biol Med 142 (2022) 105221. https://doi.org/10.1016/J.COMPBIOMED.2022.105221.

[47] A.B. Nassif, M.A. Talib, Q. Nasir, Y. Afadar, O. Elgendy, Breast cancer detection using artificial intelligence techniques: A systematic literature review, Artif Intell Med 127 (2022) 102276. https://doi.org/10.1016/J.ARTMED.2022.102276.

[48] G. Chugh, S. Kumar, N. Singh, Survey on Machine Learning and Deep Learning Applications in Breast Cancer Diagnosis, Cognit Comput 13 (2021) 1451–1470. https://doi.org/10.1007/S12559-020-09813-6/METRICS.

[49] Priyanka, K. Sanjeev, A Review Paper on Breast Cancer Detection Using Deep Learning, IOP Conf Ser Mater Sci Eng 1022 (2021) 012071. https://doi.org/10.1088/1757-899X/1022/1/012071.

[50] R. Krithiga, P. Geetha, Breast Cancer Detection, Segmentation and Classification on Histopathology Images Analysis: A Systematic Review, Archives of Computational Methods in Engineering 28 (2021) 2607–2619. https://doi.org/10.1007/S11831-020-09470-W/METRICS.

[51] S. Hasan Abdulla, A.M. Sagheer, H. Veisi, Breast Cancer Classification Using Machine Learning Techniques: A Review, Turkish Journal of Computer and Mathematics Education 12 (2021) 1970–1979.

[52] R. Roslidar, A. Rahman, R. Muharar, M.R. Syahputra, F. Arnia, M. Syukri, B. Pradhan, K. Munadi, A Review on Recent Progress in Thermal Imaging and Deep Learning Approaches for Breast Cancer Detection, IEEE Access 8 (2020) 116176–116194. https://doi.org/10.1109/ACCESS.2020.3004056.

[53] Y. Jiménez-gaona, M.J. Rodríguez-álvarez, V. Lakshminarayanan, Deep-Learning-Based Computer-Aided Systems for Breast Cancer Imaging: A Critical Review, Applied Sciences 2020, Vol. 10, Page 8298 10 (2020) 8298. https://doi.org/10.3390/APP10228298.

[54] T.G. Debelee, F. Schwenker, A. Ibenthal, D. Yohannes, Survey of deep learning in breast cancer image analysis, Evolving Systems 11 (2020) 143–163. https://doi.org/10.1007/S12530-019-09297-2/METRICS.

[55] H.P. Chan, R.K. Samala, L.M. Hadjiiski, CAD and AI for breast cancer-recent development and challenges, Br J Radiol 93 (2020). https://doi.org/10.1259/BJR.20190580.

[56] C. Kaushal, S. Bhat, D. Koundal, A. Singla, Recent Trends in Computer Assisted Diagnosis (CAD) System for Breast Cancer Diagnosis Using Histopathological Images, IRBM 40 (2019) 211–227. https://doi.org/10.1016/J.IRBM.2019.06.001.

[57] L. Zou, S. Yu, T. Meng, Z. Zhang, X. Liang, Y. Xie, A Technical Review of Convolutional Neural Network-Based Mammographic Breast Cancer Diagnosis, Comput Math Methods Med 2019 (2019). https://doi.org/10.1155/2019/6509357.

[58] J. Liu, J. Lei, Y. Ou, Y. Zhao, X. Tuo, B. Zhang, M. Shen, Mammography diagnosis of breast cancer screening through machine learning: a systematic review and meta-analysis, Clin Exp Med 23 (2023) 2341–2356. https://doi.org/10.1007/S10238-022-00895-0.

[59] M.J. Page, J.E. McKenzie, P.M. Bossuyt, I. Boutron, T.C. Hoffmann, C.D. Mulrow, L. Shamseer, J.M. Tetzlaff, E.A. Akl, S.E. Brennan, R. Chou, J. Glanville, J.M. Grimshaw, A. Hróbjartsson, M.M. Lalu, T. Li, E.W. Loder, E. Mayo-Wilson, S. McDonald, L.A. McGuinness, L.A. Stewart, J. Thomas, A.C. Tricco, V.A. Welch, P. Whiting, D. Moher, The PRISMA 2020 statement: an updated guideline for reporting systematic reviews, BMJ 372 (2021). https://doi.org/10.1136/BMJ.N71.

[60] S. Hussain, M. Ali, U. Naseem, F. Nezhadmoghadam, M.A. Jatoi, T.A. Gulliver, J.G. Tamez-Peña, Breast cancer risk prediction using machine learning: a systematic review, Front Oncol 14 (2024) 1343627. https://doi.org/10.3389/FONC.2024.1343627/BIBTEX.

[61] S. Bharati, P. Podder, M.R.H. Mondal, Artificial Neural Network Based Breast Cancer Screening: A Comprehensive Review, International Journal of Computer Information Systems and Industrial Management Applications 12 (2020) 125–137. https://arxiv.org/abs/2006.01767v1 (accessed June 23, 2024).

[62] L.G. Falconi, M. Perez, W.G. Aguilar, A. Conci, Transfer Learning and Fine Tuning in Breast Mammogram Abnormalities Classification on CBIS-DDSM Database, Advances in Science, Technology and Engineering Systems Journal 5 (2020) 154–165. https://doi.org/10.25046/AJ050220.

[63] R. Agarwal, O. Diaz, X. Lladó, R. Martí Richa Agarwal, R. Martí, Mass detection in mammograms using pre-trained deep learning models, Https://Doi.Org/10.1117/12.2317681 10718 (2018) 376–381. https://doi.org/10.1117/12.2317681.

[64] J. Deng, W. Dong, R. Socher, L.-J. Li, Kai Li, Li Fei-Fei, ImageNet: A large-scale hierarchical image database, (2010) 248–255. https://doi.org/10.1109/CVPR.2009.5206848.

[65] K. Weiss, T.M. Khoshgoftaar, D.D. Wang, A survey of transfer learning, J Big Data 3 (2016) 1–40. https://doi.org/10.1186/S40537-016-0043-6/TABLES/6.

[66] M. Alkhaleefah, P. Kumar Chittem, V.P. Achhannagari, S.C. Ma, Y.L. Chang, The Influence of Image Augmentation on Breast Lesion Classification Using Transfer Learning, 2020 International Conference on Artificial Intelligence and Signal Processing, AISP 2020 (2020). https://doi.org/10.1109/AISP48273.2020.9073516.

[67] K. He, X. Zhang, S. Ren, J. Sun, Deep residual learning for image recognition, Proceedings of the IEEE Computer Society Conference on Computer Vision and Pattern Recognition 2016-December (2016) 770–778. https://doi.org/10.1109/CVPR.2016.90.

[68] H. Nasir Khan, A.R. Shahid, B. Raza, A.H. Dar, H. Alquhayz, Multi-View Feature Fusion Based Four Views Model for Mammogram Classification Using Convolutional Neural Network, IEEE Access 7 (2019) 165724–165733. https://doi.org/10.1109/ACCESS.2019.2953318.

[69] A. Jouirou, A. Baâzaoui, W. Barhoumi, Multi-view information fusion in mammograms: A comprehensive overview, Information Fusion 52 (2019) 308–321. https://doi.org/10.1016/J.INFFUS.2019.05.001.

[70] J. Gonzalez-Fraga, V. Kober, E. Gutierrez-Lopez, J.A. Alejandro Gonzalez-Sarabia Jose Gonzalez-Fraga, J. Alejandro Gonzalez-Sarabia, J.A. Gonzalez-Fraga, E.J. Gutierrez-Lopez Alejandro Gonzalez-Sarabia, Convolutional neural networks for automatic detection of breast pathologies, Https://Doi.Org/10.1117/12.2633449 12226 (2022) 316–320. https://doi.org/10.1117/12.2633449.

[71] S.M. Pizer, R.E. Johnston, J.P. Ericksen, B.C. Yankaskas, K.E. Muller, Contrast-limited adaptive histogram equalization: Speed and effectiveness, Proceedings of the First Conference on Visualization in Biomedical Computing (1990) 337–345. https://doi.org/10.1109/VBC.1990.109340.

[72] SrivastavaNitish, HintonGeoffrey, KrizhevskyAlex, SutskeverIlya, SalakhutdinovRuslan, Dropout, The Journal of Machine Learning Research 15 (2014) 1929–1958. https://doi.org/10.5555/2627435.2670313.

[73] A. Lewkowycz, G. Gur-Ari, On the training dynamics of deep networks with L 2 regularization, (n.d.). https://doi.org/10.5555/3495724.3496126.

[74] D.A. Ragab, M. Sharkas, S. Marshall, J. Ren, Breast cancer detection using deep convolutional neural networks and support vector machines, PeerJ 7 (2019). https://doi.org/10.7717/PEERJ.6201.

[75] A. Krizhevsky, I. Sutskever, G.E. Hinton, ImageNet Classification with Deep Convolutional Neural Networks, Adv Neural Inf Process Syst 25 (2012). http://code.google.com/p/cuda-convnet/ (accessed September 28, 2023).

[76] B. Schölkopf, SVMs - A practical consequence of learning theory, IEEE Intelligent Systems and Their Applications 13 (1998) 18–21. https://doi.org/10.1109/5254.708428.

[77] U. Sajid, R.A. Khan, S.M. Shah, S. Arif, Breast cancer classification using deep learned features boosted with handcrafted features, Biomed Signal Process Control 86 (2023) 105353. https://doi.org/10.1016/J.BSPC.2023.105353.

[78] S.A. Hassan, M.S. Sayed, M.I. Abdalla, M.A. Rashwan, Breast cancer masses classification using deep convolutional neural networks and transfer learning, Multimed Tools Appl 79 (2020) 30735–30768. https://doi.org/10.1007/S11042-020-09518-W/METRICS.

[79] S. Zahoor, U. Shoaib, I.U. Lali, Breast Cancer Mammograms Classification Using Deep Neural Network and Entropy-Controlled Whale Optimization Algorithm, Diagnostics (Basel) 12 (2022). https://doi.org/10.3390/DIAGNOSTICS12020557.

[80] H.S. Das, A. Das, A. Neog, S. Mallik, K. Bora, Z. Zhao, Breast cancer detection: Shallow convolutional neural network against deep convolutional neural networks based approach, Front Genet 13 (2023). https://doi.org/10.3389/FGENE.2022.1097207.

[81] W. Ansar, A.R. Shahid, B. Raza, A.H. Dar, Breast cancer detection and localization using mobilenet based transfer learning for mammograms, Communications in Computer and Information Science 1187 CCIS (2020) 11–21. https://doi.org/10.1007/978-3-030-43364-2_2/COVER.

[82] M.S. Nazir, U.G. Khan, A. Mohiyuddin, M.S. Al Reshan, A. Shaikh, M. Rizwan, M. Davidekova, A Novel CNN-Inception-V4-Based Hybrid Approach for Classification of Breast Cancer in Mammogram Images, Wirel Commun Mob Comput 2022 (2022). https://doi.org/10.1155/2022/5089078.

[83] X. Shu, L. Zhang, Z. Wang, Q. Lv, Z. Yi, Deep Neural Networks with Region-Based Pooling Structures for Mammographic Image Classification, IEEE Trans Med Imaging 39 (2020) 2246–2255. https://doi.org/10.1109/TMI.2020.2968397.

[84] L. Shen, L.R. Margolies, J.H. Rothstein, E. Fluder, R. McBride, W. Sieh, Deep Learning to Improve Breast Cancer Detection on Screening Mammography, Scientific Reports 2019 9:1 9 (2019) 1–12. https://doi.org/10.1038/s41598-019-48995-4.

[85] H. Zhang, R. Wu, T. Yuan, Z. Jiang, S. Huang, J. Wu, J. Hua, Z. Niu, D. Ji, DE-Ada*: A novel model for breast mass classification using cross-modal pathological semantic mining and organic integration of multi-feature fusions, Inf Sci (N Y) 539 (2020) 461–486. https://doi.org/10.1016/J.INS.2020.05.080.

[86] N. Mobark, S. Hamad, S.Z. Rida, CoroNet: Deep Neural Network-Based End-to-End Training for Breast Cancer Diagnosis, Applied Sciences 2022, Vol. 12, Page 7080 12 (2022) 7080. https://doi.org/10.3390/APP12147080.

[87] R. Arora, P.K. Rai, B. Raman, Deep feature-based automatic classification of mammograms, Med Biol Eng Comput 58 (2020) 1199–1211. https://doi.org/10.1007/S11517-020-02150-8.

[88] A. Baccouche, B. Garcia-Zapirain, A.S. Elmaghraby, An integrated framework for breast mass classification and diagnosis using stacked ensemble of residual neural networks, Scientific Reports 2022 12:1 12 (2022) 1–17. https://doi.org/10.1038/s41598-022-15632-6.

[89] C.-M. Tang, X.-M. Cui, Y.U. Xiang, Y. Fan, Five Classification of Mammography Images Based on Deep Cooperation Convolutional Neural Network, American Scientific Research Journal for Engineering, Technology, and Sciences 57 (2019) 10–21. https://www.asrjetsjournal.org/index.php/American_Scientific_Journal/article/view/4942 (accessed September 28, 2023).

[90] S. Montaha, S. Azam, A.K.M. Rakibul Haque Rafid, P. Ghosh, M.Z. Hasan, M. Jonkman, F. De Boer, BreastNet18: A High Accuracy Fine-Tuned VGG16 Model Evaluated Using Ablation Study for Diagnosing Breast Cancer from Enhanced Mammography Images, Biology 2021, Vol. 10, Page 1347 10 (2021) 1347. https://doi.org/10.3390/BIOLOGY10121347.

[91] W.M. Salama, M.H. Aly, Deep learning in mammography images segmentation and classification: Automated CNN approach, Alexandria Engineering Journal 60 (2021) 4701–4709. https://doi.org/10.1016/J.AEJ.2021.03.048.

[92] A.N. Ruchay, V.I. Kober, K.A. Dorofeev, V.N. Karnaukhov, M.G. Mozerov, Segmentation of Breast Masses in Digital Mammography Based on U-Net Deep Convolutional Neural Networks, Journal of Communications Technology and Electronics 67 (2022) 1531–1541. https://doi.org/10.1134/S106422692212018X/METRICS.

[93] A. Baccouche, B. Garcia-Zapirain, C.C. Olea, A.S. Elmaghraby, Breast Lesions Detection and Classification *via* YOLO-Based Fusion Models, Computers, Materials & Continua 69 (2021) 1407–1425. https://doi.org/10.32604/CMC.2021.018461.

[94] I.A. Lbachir, I. Daoudi, S. Tallal, Automatic computer-aided diagnosis system for mass detection and classification in mammography, Multimed Tools Appl 80 (2021) 9493–9525. https://doi.org/10.1007/S11042-020-09991-3/METRICS.

[95] A. Baccouche, B. Garcia-Zapirain, C. Castillo Olea, A.S. Elmaghraby, Connected-UNets: a deep learning architecture for breast mass segmentation, Npj Breast Cancer 2021 7:1 7 (2021) 1–12. https://doi.org/10.1038/s41523-021-00358-x.

[96] M. Sandler, A. Howard, M. Zhu, A. Zhmoginov, L.C. Chen, MobileNetV2: Inverted Residuals and Linear Bottlenecks, 2018 IEEE/CVF Conference on Computer Vision and Pattern Recognition (CVPR) (2018) 4510–4520. https://doi.org/10.1109/CVPR.2018.00474.

[97] B. Zoph, V. Vasudevan, J. Shlens, Q. V. Le, Learning Transferable Architectures for Scalable Image Recognition, 2018 IEEE/CVF Conference on Computer Vision and Pattern Recognition (CVPR) (2018) 8697–8710. https://doi.org/10.1109/CVPR.2018.00907.

[98] A.H. Jahromi, M. Taheri, A non-parametric mixture of Gaussian naive Bayes classifiers based on local independent features, 19th CSI International Symposium on Artificial Intelligence and Signal Processing, AISP 2017 2018-January (2018) 209–212. https://doi.org/10.1109/AISP.2017.8324083.

[99] J. Laaksonen, E. Oja, Classification with learning k-nearest neighbors, IEEE International Conference on Neural Networks - Conference Proceedings 3 (1996) 1480–1483. https://doi.org/10.1109/ICNN.1996.549118.

[100] C. Szegedy, S. Ioffe, V. Vanhoucke, A.A. Alemi, Inception-v4, Inception-ResNet and the Impact of Residual Connections on Learning, 31st AAAI Conference on Artificial Intelligence, AAAI 2017 (2016) 4278–4284. https://doi.org/10.1609/aaai.v31i1.11231.

[101] W. Burger, M.J. Burge, Scale-Invariant Feature Transform (SIFT), (2016) 609–664. https://doi.org/10.1007/978-1-4471-6684-9_25.

[102] A. Oliva, A. Torralba, Building the gist of a scene: the role of global image features in recognition, Prog Brain Res 155 (2006) 23–36. https://doi.org/10.1016/S0079-6123(06)55002-2.

[103] N. Dalal, B. Triggs, Histograms of oriented gradients for human detection, Proceedings - 2005 IEEE Computer Society Conference on Computer Vision and Pattern Recognition, CVPR 2005 I (2005) 886–893. https://doi.org/10.1109/CVPR.2005.177.

[104] T. Ojala, M. Pietikäinen, T. Mäenpää, Multiresolution gray-scale and rotation invariant texture classification with local binary patterns, IEEE Trans Pattern Anal Mach Intell 24 (2002) 971–987. https://doi.org/10.1109/TPAMI.2002.1017623.

[105] G. Huang, Z. Liu, L. Van Der Maaten, K.Q. Weinberger, Densely Connected Convolutional Networks, 2017 IEEE Conference on Computer Vision and Pattern Recognition (CVPR) 2017-January (2017) 2261–2269. https://doi.org/10.1109/CVPR.2017.243.

[106] L. Yang, B. Li, W. Li, Z. Liu, G. Yang, J. Xiao, Very Deep Convolutional Networks for Large-Scale Image Recognition, ArXiv (2014) arXiv:1409.1556. https://doi.org/10.48550/ARXIV.1409.1556.

[107] M. Haghighat, M. Abdel-Mottaleb, W. Alhalabi, Discriminant correlation analysis for feature level fusion with application to multimodal biometrics, ICASSP, IEEE International Conference on Acoustics, Speech and Signal Processing - Proceedings 2016-May (2016) 1866–1870. https://doi.org/10.1109/ICASSP.2016.7472000.

[108] F. Chollet, Xception: Deep Learning with Depthwise Separable Convolutions, 2017 IEEE Conference on Computer Vision and Pattern Recognition (CVPR) 2017-January (2017) 1800–1807. https://doi.org/10.1109/CVPR.2017.195.

[109] A.A. Hekal, H.E.D. Moustafa, A. Elnakib, Ensemble deep learning system for early breast cancer detection, Evol Intell 16 (2023) 1045–ff1054. https://doi.org/10.1007/S12065-022-00719-W/METRICS.

[110] R. Caruana, A. Niculescu-Mizil, G. Crew, A. Ksikes, Ensemble fffselection from libraries of models, Proceedings of the Twenty-First International Conference on Machine Learning (2004) 137–144. https://doi.org/10.1145/1015330.1015432.

[111] K. He, J. Sun, X. Tang, Guided image filtering, IEEE Trans Pattern Anal Mach Intell 35 (2013) 1397–1409. https://doi.org/10.1109/TPAMI.2012.213.

[112] J. Redmon, S. Divvala, R. Girshick, A. Farhadi, You Only Look Once: Unified, Real-Time Object Detection, 2016 IEEE Conference on Computer Vision and Pattern Recognition (CVPR) 2016-December (2016) 779–788. https://doi.org/10.1109/CVPR.2016.91.

[113] F.I. Diakogiannis, F. Waldner, P. Caccetta, C. Wu, ResUNet-a: A deep learning framework for semantic segmentation of remotely sensed data, ISPRS Journal of Photogrammetry and Remote Sensing 162 (2020) 94–114. https://doi.org/10.1016/J.ISPRSJPRS.2020.01.013.

[114] N. Otsu, Threshold Selection Method from Gray-Level Histograms, IEEE Trans Syst Man Cybern 9 (1979) 62–66.

[115] O. Ronneberger, P. Fischer, T. Brox, U-net: Convolutional networks for biomedical image segmentation, Lecture Notes in Computer Science (Including Subseries Lecture Notes in Artificial Intelligence and Lecture Notes in Bioinformatics) 9351 (2015) 234–241. https://doi.org/10.1007/978-3-319-24574-4_28/COVER.

[116] L.C. Chen, G. Papandreou, I. Kokkinos, K. Murphy, A.L. Yuille, DeepLab: Semantic Image Segmentation with Deep Convolutional Nets, Atrous Convolution, and Fully Connected CRFs, IEEE Trans Pattern Anal Mach Intell 40 (2018) 834–848. https://doi.org/10.1109/TPAMI.2017.2699184.

[117] Y. Hiasa, Y. Otake, M. Takao, T. Matsuoka, K. Takashima, A. Carass, J.L. Prince, N. Sugano, Y. Sato, Cross-modality image synthesis from unpaired data using cyclegan: Effects of gradient consistency loss and training data size, Lecture Notes in Computer Science (Including Subseries Lecture Notes in Artificial Intelligence and Lecture Notes in Bioinformatics) 11037 LNCS (2018) 31–41. https://doi.org/10.1007/978-3-030-00536-8_4/FIGURES/7.

[118] TensorFlow: Large-Scale Machine Learning on Heterogeneous Distributed Systems, (n.d.). https://research.google/pubs/tensorflow-large-scale-machine-learning-on-heterogeneous-distributed-systems/ (accessed December 17, 2023).

[119] A. Paszke, S. Gross, F. Massa, A. Lerer, J. Bradbury, G. Chanan, T. Killeen, Z. Lin, N. Gimelshein, L. Antiga, A. Desmaison, A. Köpf, E. Yang, Z. DeVito, M. Raison, A. Tejani, S. Chilamkurthy, B. Steiner, L. Fang, J. Bai, S. Chintala, PyTorch: An Imperative Style, High-Performance Deep Learning Library, Neural Information Processing Systems (2019).

[120] D.P. Kingma, J.L. Ba, Adam: A Method for Stochastic Optimization, 3rd International Conference on Learning Representations, ICLR 2015 - Conference Track Proceedings (2014). https://arxiv.org/abs/1412.6980v9 (accessed June 12, 2023).

[121] T. Chen, C. Guestrin, XGBoost: A scalable tree boosting system, Proceedings of the ACM SIGKDD International Conference on Knowledge Discovery and Data Mining 13-17-August-2016 (2016) 785–794. https://doi.org/10.1145/2939672.2939785.

[122] D. Poobathy, R.M. Chezian, Edge Detection Operators: Peak Signal to Noise Ratio Based Comparison, International Journal of Image, Graphics and Signal Processing 6 (2014) 55–61. https://doi.org/10.5815/IJIGSP.2014.10.07.

[123] H. GM, K. Mori, S. Verma, L. Athanasiou, The influence of image cropping sizes on mammographic breast cancer classification using CNN, in: IEEE International Conference on Bioinformatics and Bioengineering (BIBE) , 2023.